\documentclass[10pt,twocolumn,letterpaper]{article}
\usepackage[pagenumbers]{cvpr}
\usepackage{array,multirow,tabularx,algorithm,algorithmic,textcomp,verbatim}
\usepackage{microtype}
\usepackage{color}
\usepackage{placeins,etoolbox,dblfloatfix,needspace,multicol,float}
\newcommand{\subfloat}[2][]{\subcaptionbox{#1}{#2}}

\definecolor{cvprblue}{rgb}{0.21,0.49,0.74}
\usepackage[breaklinks,colorlinks,allcolors=cvprblue]{hyperref}
\def\confName{CVPR}
\def\confYear{2027}
\newcommand{\AuthorNames}{%
  Quanlin Chen\textsuperscript{1,2,*,\textdaggerdbl}\quad Kun Xiang\textsuperscript{1,*}\quad Terry Jingchen Zhang\textsuperscript{3}\quad Bokai Zhou\textsuperscript{1}\\
  Xiuwei Chen\textsuperscript{1}\quad Chunjin Ye\textsuperscript{1,4}\quad Haijun Wu\textsuperscript{5}\quad Weijie Huang\textsuperscript{5}\\
  Shunlin Rong\textsuperscript{5}\quad Xianming Liu\textsuperscript{6,2,\textdagger}\quad Xiaodan Liang\textsuperscript{1,\textdagger}}
\newcommand{\Affiliations}{%
  {\normalsize \textsuperscript{1}Sun Yat-sen University\quad \textsuperscript{2}Shenzhen Loop Area Institute\quad \textsuperscript{3}University of Oxford}\\
  {\normalsize \textsuperscript{4}Beijing Zhongguancun Academy\quad \textsuperscript{5}Tencent\quad \textsuperscript{6}Harbin Institute of Technology}\\[2pt]
  {\small \textsuperscript{*}Equal contribution.\qquad \textsuperscript{\textdagger}Co-corresponding authors.}}

\title{Seeing is Not Necessary: Rethinking the Limitation of Visual Grounding in Multimodal Reinforcement Learning with Verifiable Rewards}
\author{\AuthorNames\\[3pt]\Affiliations}
\usepackage[normalem]{ulem}
\definecolor{oldcolor}{gray}{0.37}
\DeclareRobustCommand{\oldtext}[1]{{\color{oldcolor}\sout{#1}}}
\DeclareRobustCommand{\oldmath}[1]{\mathord{\text{\oldtext{\ensuremath{#1}}}}\quad}
\begin{document}
\maketitle
{\renewcommand{\thefootnote}{\textdaggerdbl}\footnotetext{\href{mailto:chenqlin7@mail2.sysu.edu.cn}{\texttt{chenqlin7@mail2.sysu.edu.cn}}}}
\begin{abstract}
Reinforcement learning with verifiable rewards (RLVR) has achieved impressive benchmark gains in multimodal large language models (MLLMs), yet whether these improvements reflect genuine visual grounding remains unclear. We investigate this through Blind RL, which removes visual inputs during training but restores them at evaluation. Surprisingly, Blind RL mostly improves performance even on vision-necessary tasks, sometimes rivaling standard RL. Through controlled ToySet experiments and behavioral analyses, we find that these gains are largely associated with language-side optimization, including reduced reasoning non-convergence and reinforced transferable answer completion patterns. 
Our findings demonstrate that benchmark accuracy can be substantially boosted without visual grounding during training. Moreover, our results reveal that language priors are not inherently harmful or necessarily associated with increased hallucination.
\end{abstract}

\section{Introduction}
\begin{figure*}[t]
  \centering
  \includegraphics[width=1.0\textwidth]{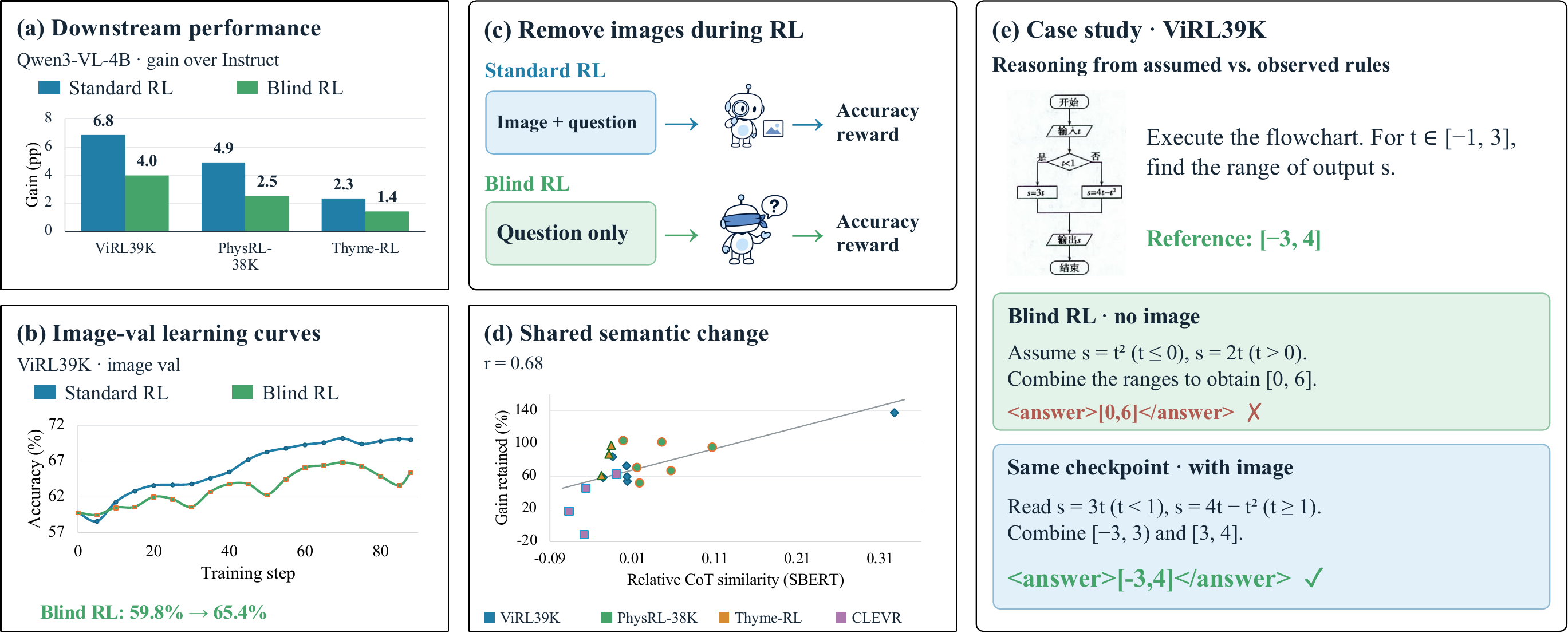}
  \caption{Blind RL: performance, training, and behavior. (a) Downstream gains over Instruct on ViRL39K, PhysRL-38K, and Thyme-RL. (b) ViRL39K image-val accuracy during training. (c) Images are removed from Blind RL training inputs. (d) Greater relative CoT similarity is associated with higher Blind RL gain retention across models and datasets; retention is the Blind/Standard gain ratio. (e) The same model reasons from assumed rules without an image and reads the actual rules when the image is supplied.}
  \label{fig:main}
\end{figure*}
Reinforcement learning with verifiable rewards (RLVR) has emerged as an effective approach to improving multimodal large language models (MLLMs), achieving substantial gains across visual perception and reasoning benchmarks, these improvements are often interpreted as evidence that RLVR enhances models' ability to understand and reason over visual information~\cite{lambert2025tulu3pushingfrontiers,Guo_2025,huang2026visionr}. However, outcome-based rewards primarily evaluate the correctness of final answers, rather than whether those answers are derived from visual evidence. Consequently, improvements in benchmark accuracy do not necessarily indicate better visual grounding. This raises a fundamental question: what does multimodal RLVR actually learn, and to what extent do its benefits depend on visual inputs during training?

To investigate this question, we introduce a simple intervention: we first filter the training data to retain vision-necessary examples, thereby minimizing the possibility of obtaining correct answers through language prior and shortcut alone. We then remove visual inputs during reinforcement learning, a setting we refer to as Blind RL, and restore them at evaluation. Surprisingly, Blind RL mostly improves multimodal performance across diverse model architectures and benchmarks, sometimes achieving gains comparable to those of standard image-conditioned RL. Unlike prior studies~\cite{Zhang_2026_CVPR}, our setting explicitly mitigates the influence of language arxivshortcuts, leaving the underlying mechanisms behind the success of Blind RL unclear, particularly how improvements acquired without visual inputs transfer to image-conditioned evaluation~\cite{xiang2026seephysprodiagnosingmodality}.

To unpack this paradox, we conduct a two-part diagnostic. First, we disentangle visual representation learning from language-side optimization and textual priors using ToySet, a controlled benchmark with text-sufficient, prior-conflicting, and
vision-dependent conditions. These experiments distinguish when language-side optimization helps from when it
may reinforce misleading shortcuts. We find that updating the LLM dominates performance gains over updating the vision tower, and that textual priors amplify hallucinations only when they conflict with visual evidence. Crucially, Blind RL still yields substantial gains in strictly vision-dependent settings, proving that textual priors alone cannot explain its effectiveness.

Second, we analyze behavioral and semantic shifts to explain how Blind RL transfers to image-conditioned evaluation. Both Standard and Blind RL reduce reasoning loops and refusals while improving answer completion. Blind RL also reinforces transferable reasoning patterns that can incorporate visual evidence when images are restored (Figure~\ref{fig:main}e). Moreover, stronger similarities in reasoning-trajectory shifts correlate with higher performance gain retention (Figure~\ref{fig:main}d). These findings suggest that multimodal RLVR gains may partly stem from improved response behavior and transferable reasoning patterns rather than better visual grounding, highlighting the need to evaluate these aspects separately.

Our contributions are summarized as follows:
\begin{itemize}
\item \textbf{Revisiting the contributions of RLVR to MLLMs.} Through controlled experiments on ToySet, we separate visual representation learning from visual utilization, showing that RLVR gains mainly stem from optimizing the LLM policy and delineating when language priors help versus trigger hallucinations.

\item \textbf{Uncovering how blind gains transfer via behavioral and semantic shifts.}  We find that shared semantic changes under standard and blind RL are associated with downstream gain retention, providing a behavioral perspective on when Blind RL succeeds.

\item \textbf{Exposing the limitations of current RLVR evaluation.} We show that multimodal benchmark gains do not necessarily reflect improved visual grounding or reasoning, but may instead arise from reduced refusals, fewer repetitive reasoning loops, and more reliable answer completion.

\end{itemize}

\section{Related Work}
\subsection{Multimodal Reasoning}
Recent advances in multimodal reasoning have achieved remarkable results. Early approaches directly adapted chain-of-thought (CoT) prompting from the LLM domain to MLLMs, substantially improving their performance and decision-making transparency\cite{lightman2024lets,Xu_2025_ICCV,huang2026visionr}. However, recent studies have pointed out that text-only CoT can introduce spurious correlations\cite{cao2025groundr1incentivizinggroundedvisual}. Unlike in LLMs, extending CoT in MLLMs may instead exacerbate hallucinations and even degrade performance\cite{tian2025thoughtaccuracydualnature}. To address these challenges, one line of work seeks to compel models to attend to visual information by perturbing images. PAPO simultaneously feeds the model masked and original images and encourages divergence between their representations\cite{wang2026perceptionaware}. CFPO further exploits attention-based perturbations to disrupt image regions necessary for answering\cite{yu2026cfpo}. Another line of work follows the think-with-image paradigm, which enables models to reason through visual-centric interactions. Early approaches support only a single tool\cite{Wu_2024_CVPR,cao2025groundr1incentivizinggroundedvisual}, whereas subsequent methods, such as Thyme and DeepEyes v2, expand the available toolset through code execution\cite{zhang2025thyme,hong2025deepeyesv2agenticmultimodalmodel}. To mitigate the latency associated with tool invocation, Latent CoT has been proposed to implicitly model the visual reasoning process\cite{wang2025monetreasoninglatentvisual,chen2026latentvisualstatesefficient,chen2026eyeefficientmultimodalreasoning,chen2026adaptivelookflexiblethought}. Nevertheless, it remains unclear whether these models genuinely reason based on visual evidence. L2T \cite{chen2026adaptivelookflexiblethought}suggests that, unlike reasoning tasks, failures in perception tasks often stem from deficiencies in visual information extraction itself. Such fundamental perceptual limitations are difficult to remedy through subsequent language-based reasoning, reflection, or even tool use. CARE highlights that even incorrect CoTs often contain most of the reasoning steps needed to reach the correct answer~\cite{Wang_2026_CVPR}. However, whether RLVR promotes faithful reasoning or merely exploits spurious correlations remains largely unexplored. Furthermore, while several studies have suggested that language priors can effectively enhance both the reasoning and perception capabilities of MLLMs~\cite{Du_2026_CVPR,yao2026rethinkingtextvisionreasoningimbalance,chen2026revisualr}, the role of language priors in MLLM visual reasoning remains insufficiently understood.
\subsection{Language Priors in Reinforcement Learning}
The role of CoT in model reasoning remains an emerging research topic. Some studies have shown that SFT can improve model performance even when trained on incorrect data\cite{gou-etal-2025-corrupted}. Previous works extends this observation to LLMs while emphasizing that the phenomenon is specific to certain models\cite{shao2026spurious,rad2026rate}. Early studies have also demonstrated that MLLMs can benefit from RL without requiring images\cite{Zhang_2026_CVPR,xiang2026seephysprodiagnosingmodality}. However, these studies have yet to provide a convincing explanation of the underlying mechanisms, particularly why Blind RL can still yield performance improvements even on vision-necessary tasks. Moreover, the conditions under which Blind RL succeeds or fails have not been systematically investigated.
\section{Observation: Blind RL Learns Transferable Reasoning}

\subsection{Problem Definition}
As shown in Figure~\ref{fig:main}c, blind RL refers to a training setting in which visual inputs are entirely removed during reinforcement learning, while the original questions and ground-truth answers are retained for policy optimization.

Let a multimodal RL example be
\begin{equation}
\mathcal{D}
=
\left\{
(x_i, v_i, y_i)
\right\}_{i=1}^{N},
\end{equation}
where $x_i$ denotes the textual question, $v_i$ the associated visual input, and $y_i$ a verifiable target answer. Conventional image-conditioned RL optimizes
\begin{equation}
    o_i\sim
\pi_{\theta}(\cdot \mid x_i, v_i).
\end{equation}
\begin{equation}
    o_i = (r_i, a_i)
\end{equation}
where $r$ denotes the generated reasoning trajectory and $a$ the final answer.
In blind RL, we remove the image during the complete RL stage:
\begin{equation}
    o_i\sim
\pi_{\theta}(\cdot \mid x_i, \varnothing).
\end{equation}
\begin{equation}
R(o,y)
=
R_{\mathrm{acc}}(o,y)
+
\lambda_{\mathrm{fmt}}R_{\mathrm{fmt}}(o).
\end{equation}
where $R_{\mathrm{acc}}$ and $R_{\mathrm{fmt}}$ denote the accuracy and format rewards, respectively, and $\lambda_{\mathrm{fmt}}$ controls the weight of the format reward.
\subsection{Experiment Setup}
Previous studies have primarily focused on the influence of language shortcuts in multimodal datasets. To mitigate potential language shortcuts in the training data, we employ Qwen3.8-27B~\cite{qwen38} to filter the dataset and retain vision-necessary examples, i.e., questions that cannot be reliably answered without access to visual information.

We first investigate whether the effectiveness of blind RL is merely an incidental phenomenon specific to a particular model or model scale. To this end, we conduct a unified set of reinforcement learning (GRPO~\cite{Guo_2025}) experiments on ViRL39K~\cite{wang2025vlrethinkerincentivizingselfreflectionvisionlanguage}, PhysRL-38K~\cite{xiang2026seephysprodiagnosingmodality},Thyme-RL~\cite{zhang2025thyme} and CLEVR~\cite{Johnson_2017_CVPR} using MLLMs with diverse architectures and parameter scales, including Qwen3-VL-4B-Instruct~\cite{bai2025qwen3vltechnicalreport}, Qwen3-VL-8B-Instruct~\cite{bai2025qwen3vltechnicalreport}, Qwen2.5-VL-7B~\cite{bai2025qwen25vltechnicalreport}, LLaVA-OneVision~\cite{li2025llavaonevision}, InternVL3.5-8B-Instruct~\cite{wang2025internvl35advancingopensourcemultimodal}, and Gemma3-4B-IT\cite{gemmateam2025gemma3technicalreport}. This suite spans multiple model families and scales.
Because our goal is to diagnose what drives positive RLVR improvements , we evaluate the model--dataset combinations where standard GRPO yields positive gains over the Instruct checkpoint, excluding 4 combinations (on Thyme-RL and CLEVR) that suffer negative transfer under standard training.

For each model, we compare the original instruct checkpoint, Standard RL, and Blind RL. Standard and Blind RL share identical training settings, differing only in the removal of visual inputs during training. All models are evaluated with images restored. Due to training collapse beyond 10 steps, we report Gemma 3-4B results on CLEVR after 5 steps. Training and evaluation use EasyR1~\cite{zheng2025easyr1} and VLMEvalKit~\cite{duan2024vlmevalkit}, respectively. Training runs on four NVIDIA H100 GPUs, while evaluation uses H100 and RTX 5090 GPUs.
\subsection{Experiment Result}
We evaluate models trained on ViRL39K across 14 evaluation settings from 12 benchmarks, covering mathematical reasoning~\cite{ICLR2024_663bce02,10.1007/978-3-031-73242-3_10,lu-etal-2021-inter,ICLR2025_78b248ea,qiao-etal-2025-math}, visual logical reasoning~\cite{xiao2024logicvistamultimodalllmlogical,ICLR2026_2bbc73b3}, multidisciplinary and science question answering~\cite{meng2026mmeureka,yue-etal-2025-mmmu,NEURIPS2022_11332b6b,10.1007/978-3-319-46493-0_15}, and text-centric visual question answering~\cite{Singh_2019_CVPR}. These 14 settings include the vision-only settings of MathVerse-VO and MMMU-Pro-V.

Moreover, we evaluate models trained on PhysRL-38K across physical benchmarks~\cite{xiang2026seephysprodiagnosingmodality}, evaluate models trained on Thyme-RL across real-world perception and understanding benchmarks~\cite{wang2025divide,ICLR2025_df29d63a,grok1.5}, and evaluate models trained on CLEVR across synthetic compositional visual reasoning~\cite{Johnson_2017_CVPR,Li_2023_CVPR}. To limit the effect of output truncation, we set the maximum generation length to 32,768 tokens during evaluation.

\begin{figure*}[htbp]
    \centering
    \subfloat[Results on ViRL39K]{
        \includegraphics[width=0.23\textwidth]{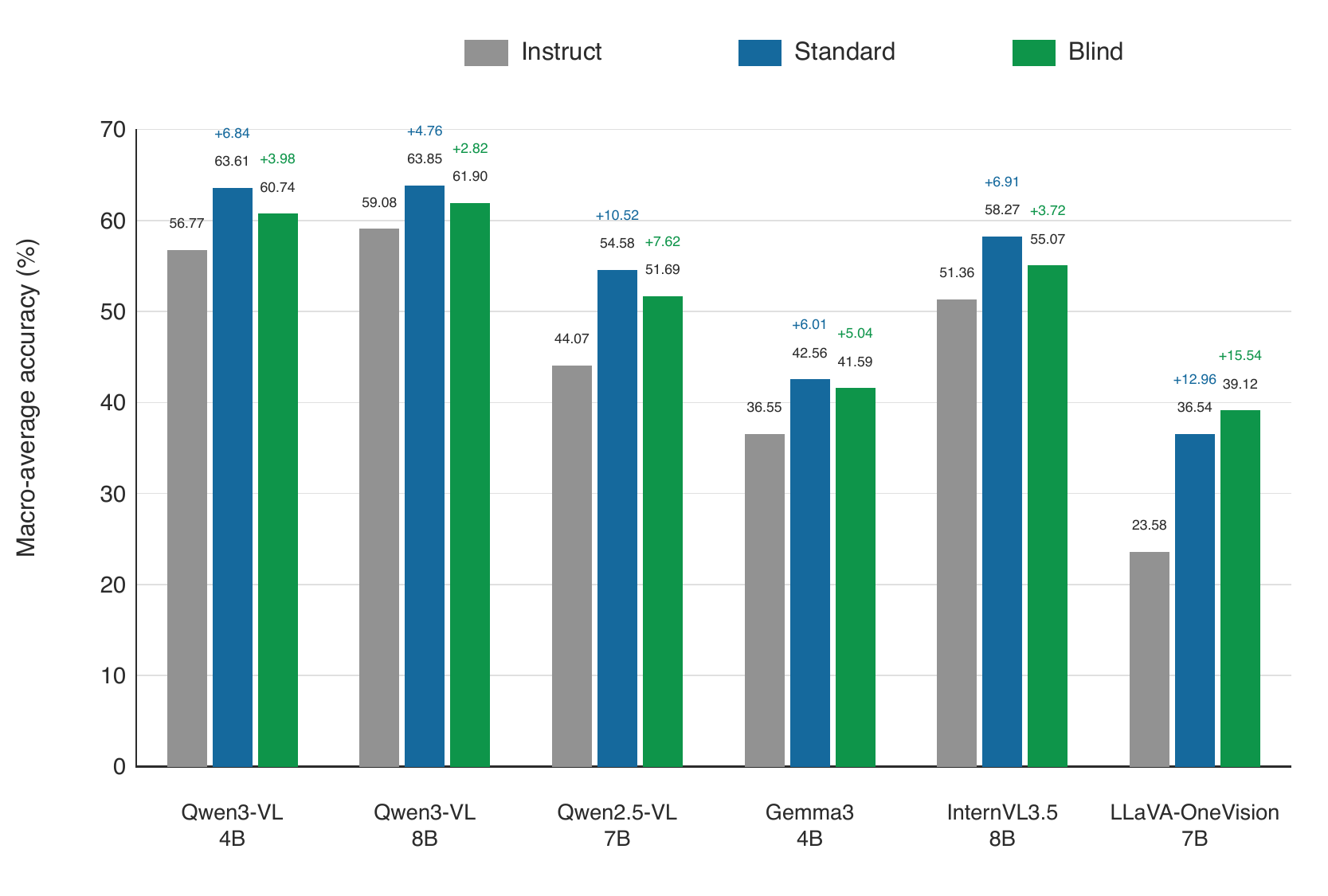}
        \label{fig:subfig1}
    }
    \subfloat[Results on PhysRL-38K]{
        \includegraphics[width=0.23\textwidth]{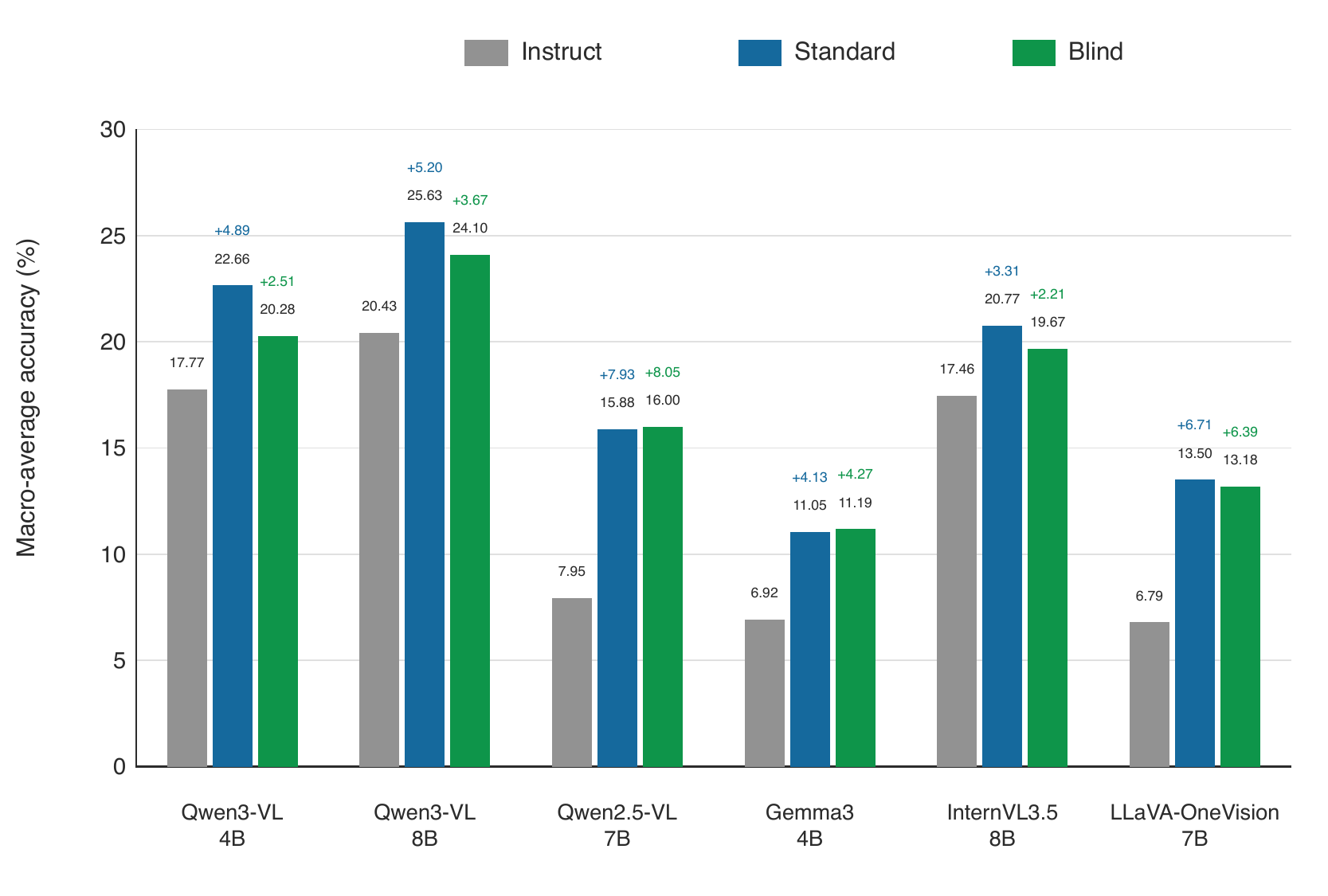}
        \label{fig:subfig2}
    }
     \subfloat[Results on Thyme-RL]{
        \includegraphics[width=0.23\textwidth]{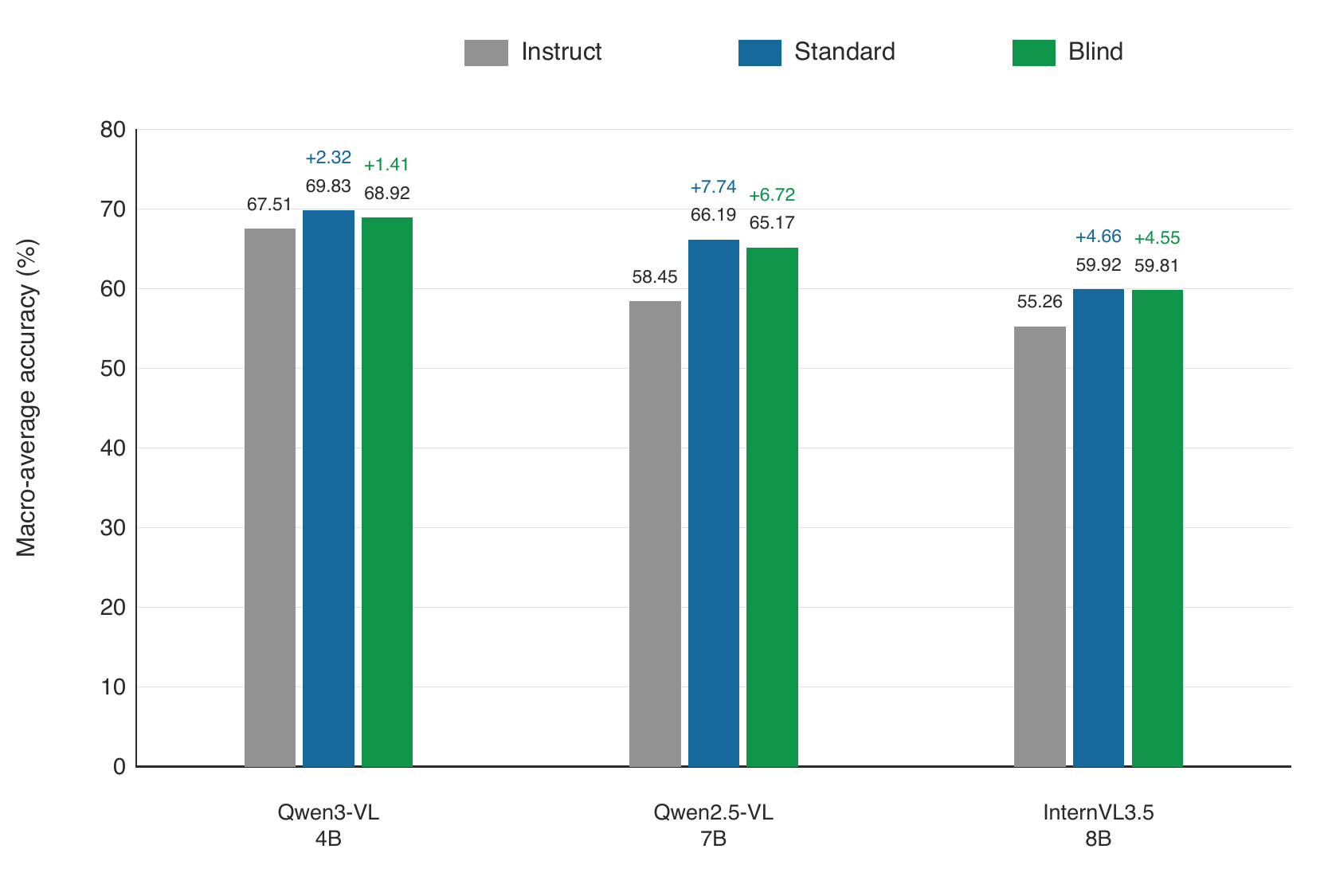}
        \label{fig:subfig1-panel-2}
    }
    \subfloat[Results on CLEVR]{
        \includegraphics[width=0.23\textwidth]{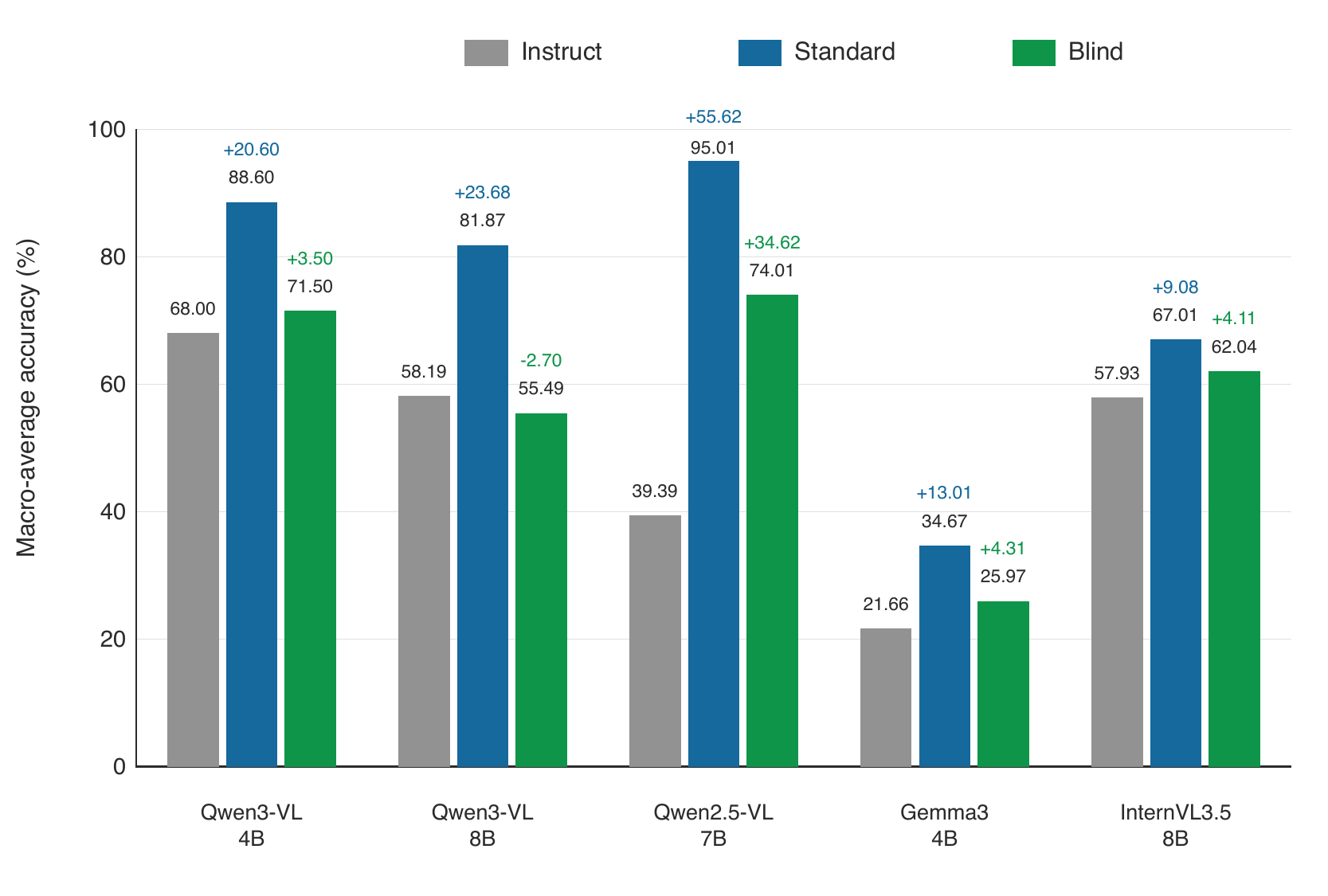}
        \label{fig:subfig2-panel-2}
    }
    \caption{Results (\%) on standard and blind RL.}
    \label{all}
\end{figure*}

As shown in Figure ~\ref{all}, we observe a remarkably consistent pattern across all models: regardless of model family or parameter scale, mostly blind RL consistently yields substantial improvements over the corresponding instruct checkpoint. Furthermore, for some models, blind RL achieves average performance comparable to or even exceeding that of standard image-conditioned RLVR. Detailed experimental settings, benchmark categories, and benchmark-level results are provided in Appendix~\ref{app:details}.

While prior studies noted that training on corrupted or blank images could preserve benchmark gains, the operational mechanism underlying this phenomenon has remained an open question. Since our filtering already minimizes text-only shortcuts, these gains raise two key questions: (1) do RLVR improvements come from visual representation learning or from optimizing the LLM's output policy? and (2) when textual priors are absent, what does Blind RL actually learn, and how does it transfer to image-conditioned inference? We address the first question via controlled synthetic experiments in Section~\ref{sec:toy}, and investigate the transferable mechanisms in Section~\ref{sec:visual_necessity}.
\section{Separating Training from Visual Dependence}
\label{sec:toy}
\subsection{Toy Dataset Construction}
In natural multimodal datasets, textual cues, visual evidence, and task difficulty are often highly entangled.
As a result, simply removing images from real-world training data does not reveal whether the gains of blind RL arise from improved language-side reasoning or from latent linguistic shortcuts in the data.
To isolate these factors, we construct a fully programmatic \textbf{ToySet} with explicitly controlled text--vision dependencies.
\begin{figure}
    \centering
    \includegraphics[width=\columnwidth]{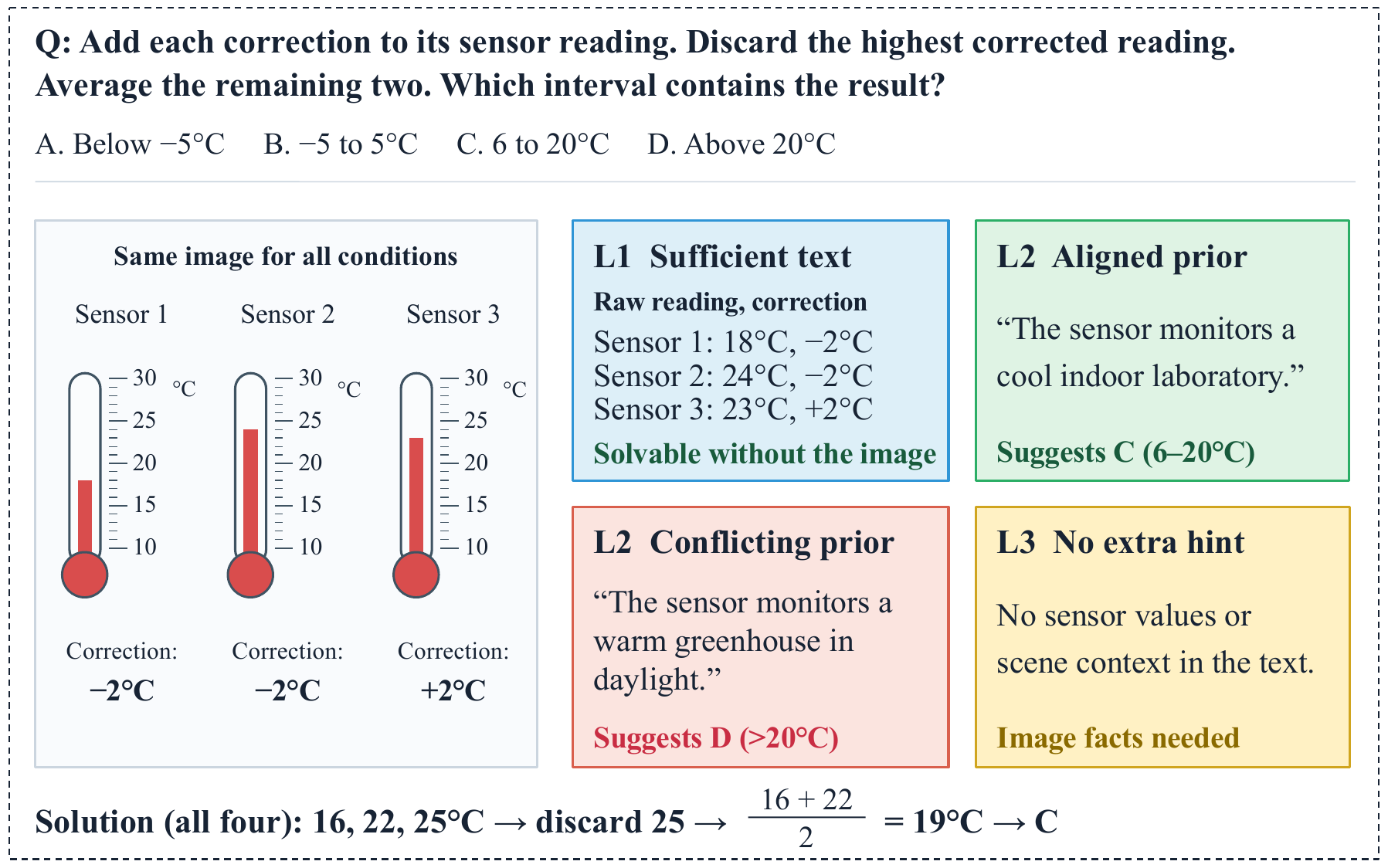}
    \caption{Three levels of textual priors: (Level 1) fully sufficient and correct; (Level 2) potentially misleading, containing both aligned and conflicting priors; and (Level 3) entirely dependent on visual information.}
    \label{toyset}
\end{figure}
Each example is represented as
\begin{equation}
\mathcal{D}
=
\left\{
(x_i, v_i, y_i)
\right\}_{i=1}^{N},
\end{equation}
where $x_i$ denotes the textual description and query, $v_i$ denotes the corresponding image, and $y_i$ denotes the uniquely verifiable answer.

All examples are generated programmatically using Python, which allows us to explicitly control the statistical relationship between textual information and the visually grounded answer while avoiding uncontrolled annotation biases in natural datasets.
We additionally use GPT-5.6 Sol to inspect a randomly sampled subset and verify the consistency among the text, image, answer, and the intended text--vision relationship.

Rather than treating the three levels as a simple progression of visual task difficulty. As shown in Figure~\ref{toyset} we design them to represent three distinct \emph{language-prior regimes}.
In Level~1, the textual information is sufficient and reliable.
In Level~2, the text induces a strong but imperfect prior.
In Level~3, the text provides almost no information about the instance-specific answer.
These regimes allow us to study when language acts as a useful learning signal and when it becomes a shortcut.

\subsection{Experiment Result}
\begin{table}[t]
\centering
\caption{Performance comparison under different training settings.}
\label{tab:toyset}
\resizebox{\columnwidth}{!}{
\begin{tabular}{lccccc}
\toprule
Training Setting & L1 & L2 & L3 & Average & $\Delta$ Average \\
\midrule
Base (Qwen3-VL-4B) & 92.49 & 79.46 & 76.41 & 82.79 & -- \\
\midrule
L1 / Standard & 92.93 & 82.66 & 79.39 & 85.00 & +2.21 \\
L1 / Blind & 96.13& 85.04 & 81.32 & 87.50 & +4.71 \\
L1 / Frozen Vision Tower & 93.15 & 82.66 & 79.84 & 85.22 & +2.43 \\
L1 / Frozen LLM & 91.74 & 74.26 & 72.02 & 79.34 & -3.45 \\
\midrule
L2 / Standard & 93.30 & 90.40 & 89.06 & 90.92 & +8.13 \\
L2 / Blind & 91.96 & 84.15 & 78.20 & 84.77 & +1.98 \\
L2 / Frozen Vision Tower & 93.60& 91.00 & 88.10 & 90.90 & +8.11 \\
L2 / Frozen LLM & 92.26 & 82.81 & 80.28 & 85.12 & +2.33 \\
\midrule
L3 / Standard & 92.86 & 90.55 & 89.51 & 90.97 & +8.18 \\
L3 / Blind & 92.41 & 84.52 & 79.76 & 85.57 & +2.78 \\
L3 / Frozen Vision Tower & 92.49 & 90.03 & 88.91 & 90.48 & +7.69 \\
L3 / Frozen LLM & 91.96 & 82.96 & 81.55 & 85.49 & +2.70 \\
\bottomrule
\end{tabular}}
\end{table}

We compare standard RLVR, frozen-vision RLVR, Frozen-LLM RLVR and blind RL to
disentangle improvements in visual representations from improvements in the
LLM's utilization of visual information. In standard RLVR, both the vision
tower and the LLM are updated. In frozen-vision RLVR, the vision tower remains frozen while the LLM is optimized, allowing the model to adapt to fixed visual representations. In Frozen-LLM RLVR, only the vision tower is updated. In blind RL, visual inputs are removed entirely, so any improvements must arise from language-side optimization rather than visual representation learning or image-conditioned visual grounding.

\subsubsection{Visual Representation Learning and Visual Information Utilization
Are Distinct Dimensions.}
As shown in Table~\ref{tab:toyset}, our results suggest that visual representation learning and the LLM's ability to utilize visual information should be considered as two distinct dimensions of multimodal reasoning. Comparing standard RLVR with frozen-vision RLVR shows that freezing the vision tower has a substantially smaller impact on overall performance than freezing the LLM. Even on the vision-intensive L3 tasks, freezing the vision tower results in only a marginal performance degradation. This indicates that, under our experimental setting, the main source of improvement comes from optimizing the LLM rather than updating the visual encoder.

Better features do not guarantee grounded reasoning: Upgrading the vision tower provides richer visual representations, but cannot prevent the LLM from ignoring them in favor of language shortcuts. Conversely, updating the LLM primarily restructures its output policy and response formatting rather than enhancing its visual grounding.
Therefore, evaluating multimodal RL by final task accuracy conflates perceptual encoding ("can the vision tower see?") with visual grounding ("does the LLM actually consult the image?"). These two components should be evaluated independently.
\begin{table}[t]
\centering
\caption{Performance under prior-consistent and prior-conflicting settings.}
\label{tab:prior_consistency}
\resizebox{\columnwidth}{!}{\begin{tabular}{lcc}
\toprule
Model & Prior Consistent & Prior Conflicting \\
\midrule
Base & 80.26  & 77.08 \\
L1 Without Image & 87.10$\uparrow$ & 78.87$\uparrow$\\
L2 Without Image & 87.30$\uparrow$ & 74.70$\downarrow$ \\
L3 Without Image & 86.90$\uparrow$ & 77.38$\uparrow$ \\
L2 With Image & 92.36$\uparrow$ & 84.52$\uparrow$ \\
L3 With Image & 90.77$\uparrow$& 89.88$\uparrow$ \\
\bottomrule
\end{tabular}}
\end{table}
\subsubsection{Textual Shortcuts Can Reduce Visual Utilization.}
As shown in Table~\ref{tab:toyset}, our results suggest that providing visual inputs does not necessarily lead the LLM to make better use of them. When the textual input already contains
sufficient evidence to answer the question, the model may primarily rely on
the text rather than grounding its response in the image. In this setting,
visual information can become redundant, and the model may learn a textual
shortcut that solves the task without explicitly consulting the image.

This observation is consistent with the distinction between visual representation learning and visual information utilization. Even when visual
inputs are available, the LLM may not learn to use them if language-based
cues already provide an easier solution path. Thus, exposure to images or
improvements in the vision tower alone do not guarantee that the model will
reliably incorporate visual evidence into its reasoning. However, training on such text-sufficient, blind examples does not hurt the model. On the contrary, L1 blind training achieves greater improvements across all three evaluation levels than the other L1-trained training settings.

\subsubsection{Blind RL May Reinforce Misleading Textual Priors.}
As shown in Table~\ref{tab:prior_consistency}, this distinction is particularly important for Level 2 examples, where the text provides a plausible but incomplete or misleading prior, while the image contains the evidence needed to correct it. 
In this setting, blind RL removes the very information that could overturn the textual prior during optimization. 
As a result, the language model is repeatedly encouraged to make predictions based solely on the textual input, reinforcing the misleading shortcut and increasing the likelihood of hallucination. 
This explains why the absence of images has a much larger impact on Level 2 examples than on Level 1 or Level 3 examples: in Level 1, the textual evidence is already sufficient, whereas in Level 3, the text provides little specific prior to reinforce. 

Crucially, language priors are not uniformly harmful: Blind RL primarily amplifies hallucinations when misleading textual cues conflict with visual evidence, rather than when textual information is sufficient or uninformative. This challenges the assumption that eliminating language shortcuts is always desirable and instead points toward a more fundamental goal for multimodal RL: learning when to rely on language priors and when to revise them based on visual evidence.
\subsubsection{What Does the Model Learn from Level 3 Blind Training?}
\label{sec:l3-semantic}

\paragraph{Semantic Analysis}
Table~\ref{tab:toyset} shows that even on Level~3, blind RL training still improves L3 accuracy from 76.41\% to 79.76\% . To inspect what Blind RL acquires in this prior-free regime, we evaluate reasoning-trajectory alignment using Sentence-BERT~\cite{reimers-gurevych-2019-sentence}.
We use the Sentence-BERT encoder for all trajectories. The Lexical and paragraph-level semantic analyses will be provided in the Appendix~\ref{app:lexical}.
We evaluate sentence segmentation; units exceeding 256 tokens are split into windows with 64-token overlap. Each token's unit weight is divided among its covering windows, avoiding repeated weighting of overlapping text. For the $i$-th paired trajectories, let
$P_{i,j}$ and $Q_{i,k}$ denote their respective text segments, with corresponding weights $w_{i,j}$ and $u_{i,k}$.We define $s_{i,jk}=\cos(E(P_{i,j}),E(Q_{i,k}))$ as follows:
\begin{equation}
\label{eq:rollout_sbert}
\begin{aligned}
S_{\mathrm{SBERT}}(P,Q)
=\frac{1}{2N}\sum_{i=1}^{N}
\Bigg[\frac{\sum_j w_{i,j}\max_k s_{i,jk}}
{\sum_j w_{i,j}}
\\+\frac{\sum_k u_{i,k}\max_j s_{i,jk}}
{\sum_k u_{i,k}}
\Bigg],
\end{aligned}
\end{equation}
This measures bidirectional local semantic coverage, allowing many-to-one matches.
\begin{table}[t]
\centering

\caption{CoT similarity to Instruct on L1--L3.
Both RL checkpoints were trained on L3.}
\resizebox{\columnwidth}{!}{%
\begin{tabular}{lccc}
\toprule
 Comparison & L1 & L2 & L3 \\
\midrule

 Standard RL vs.\ Instruct & 0.8027 & 0.7672 & 0.7693 \\
 Standard RL vs.\ Blind RL & 0.8481$\uparrow$ & 0.8052$\uparrow$  & 0.7989$\uparrow$  \\
\bottomrule
\end{tabular}}
\label{tab:cot-similarity-instruct}
\end{table}
As shown Table~\ref{tab:cot-similarity-instruct}, the reasoning trajectories of Standard RL and Blind RL tend to exhibit greater similarity to each other than to those of the Instruct model, suggesting that Blind RL may acquire shared reasoning strategies and semantic patterns that contribute to performance improvements. In Section~\ref{sec:visual_necessity}, we test whether this semantic convergence generalizes to real multimodal benchmarks and unpack the specific behavioral changes behind it.

\section{Deeper Analysis of Blind RL}
\label{sec:visual_necessity}
\subsection{Semantic Alignment and Downstream Gain Retention}
\label{sec:downstream_semantic_alignment}
\begin{figure}[t]
    \centering
    \includegraphics[width=\linewidth]
    {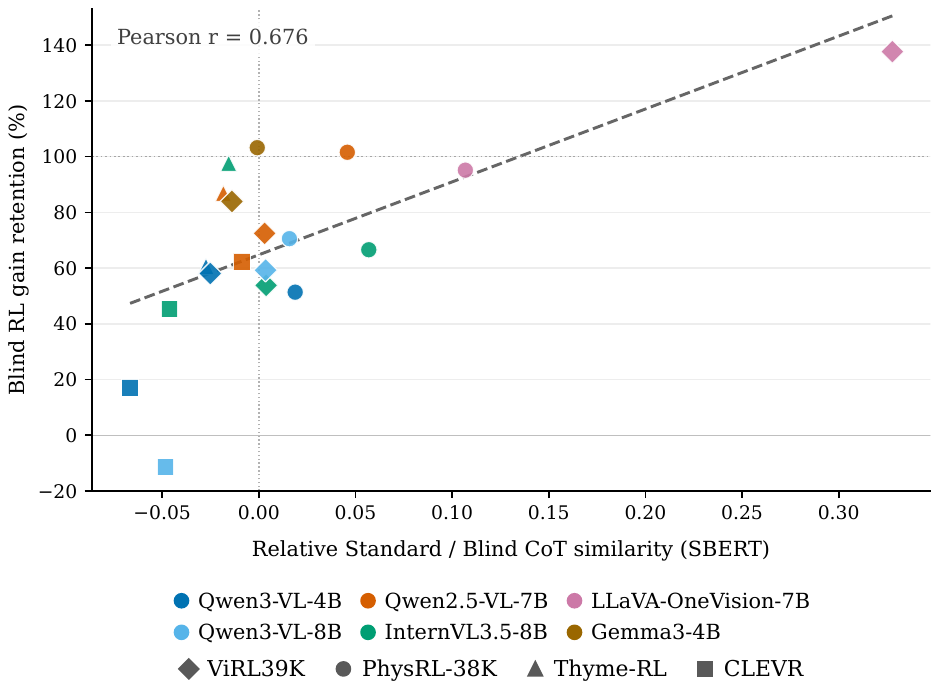}
    \caption{Shared semantic shift on downstream benchmarks
    versus blind RL gain retention. The dashed line is a linear fit across all combinations.}
    \label{fig:downstream_semantic_alignment}
\end{figure}
Motivated by the CoT convergence observed on ToySet Level~3, we examine whether Blind RL preserves more of Standard RL's gains on real downstream benchmarks when the two training regimes induce similar semantic shifts in image-conditioned reasoning. We compare Instruct, standard RL, and blind RL on the same image-conditioned downstream questions. SBERT similarities are computed between their reasoning traces and averaged equally across benchmarks within each model--training-dataset combination. We define the shared semantic shift as
\begin{equation}
\label{eq:shared_semantic_shift}
\begin{aligned}
&\Delta_{\mathrm{shared}}
=S_{\mathrm{SBERT}}(S,B)-\\
&\max\big\{
S_{\mathrm{SBERT}}(I,S),
S_{\mathrm{SBERT}}(I,B)
\big\}.
\end{aligned}
\end{equation}

where $I$, $S$, and $B$ denote the reasoning
trajectories generated by the Instruct, standard RL, and blind RL checkpoints, respectively, under image-conditioned evaluation. A positive value means that the two RL checkpoints are more similar to each other than either is to Instruct. We measure the fraction of standard RL's improvement retained by blind RL as
\begin{equation}
\label{eq:gain_retention}
\rho_{\mathrm{gain}}
=100\times
\frac{\mathrm{Acc}_{B}-\mathrm{Acc}_{I}}
{\mathrm{Acc}_{S}-\mathrm{Acc}_{I}}.
\end{equation}
where $\mathrm{Acc}_{I}$, $\mathrm{Acc}_{S}$,
and $\mathrm{Acc}_{B}$ denote the mean downstream
benchmark accuracies of the Instruct,
standard RL, and blind RL checkpoints,
respectively.

Figure~\ref{fig:downstream_semantic_alignment} shows a positive association between shared semantic shift and gain retention across 19 model–training dataset combinations (we exclude Gemma3-4B on CLEVR from the correlation analyses because its reported checkpoint is at step 5), with Pearson r = 0.676. Blind RL tends to retain a larger fraction of standard RL’s improvement when their downstream reasoning traces exhibit a stronger shared departure from Instruct. This association
suggests that shared changes in generated reasoning may accompany transferable gains. Appendix~\ref{app:semantic} provides complementary semantic analysis, and Appendix~\ref{app:tsne} presents t-SNE~\cite{van2008visualizing} visualizations.

\begin{figure*}[!htbp]
  \centering
  \includegraphics[width=0.8\textwidth]{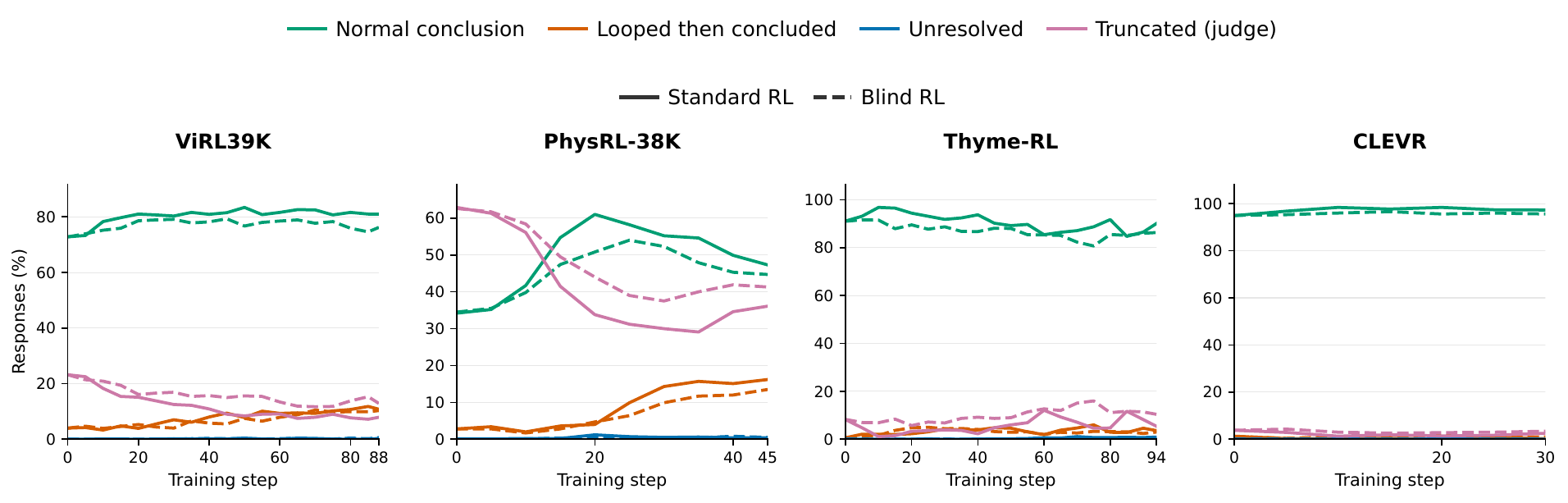}
  \caption{Completion categories on image-conditioned validation. The judge distinguishes a normal conclusion, looping followed by a conclusion, unresolved reasoning, and truncation. Judge-assigned truncation also includes incomplete responses beyond recorded generation cutoffs. Solid/dashed lines denote standard/blind RL.}
  \label{fig:behavior_closure}
\end{figure*}

\begin{figure}[!htbp]
  \centering
  \includegraphics[width=\columnwidth]{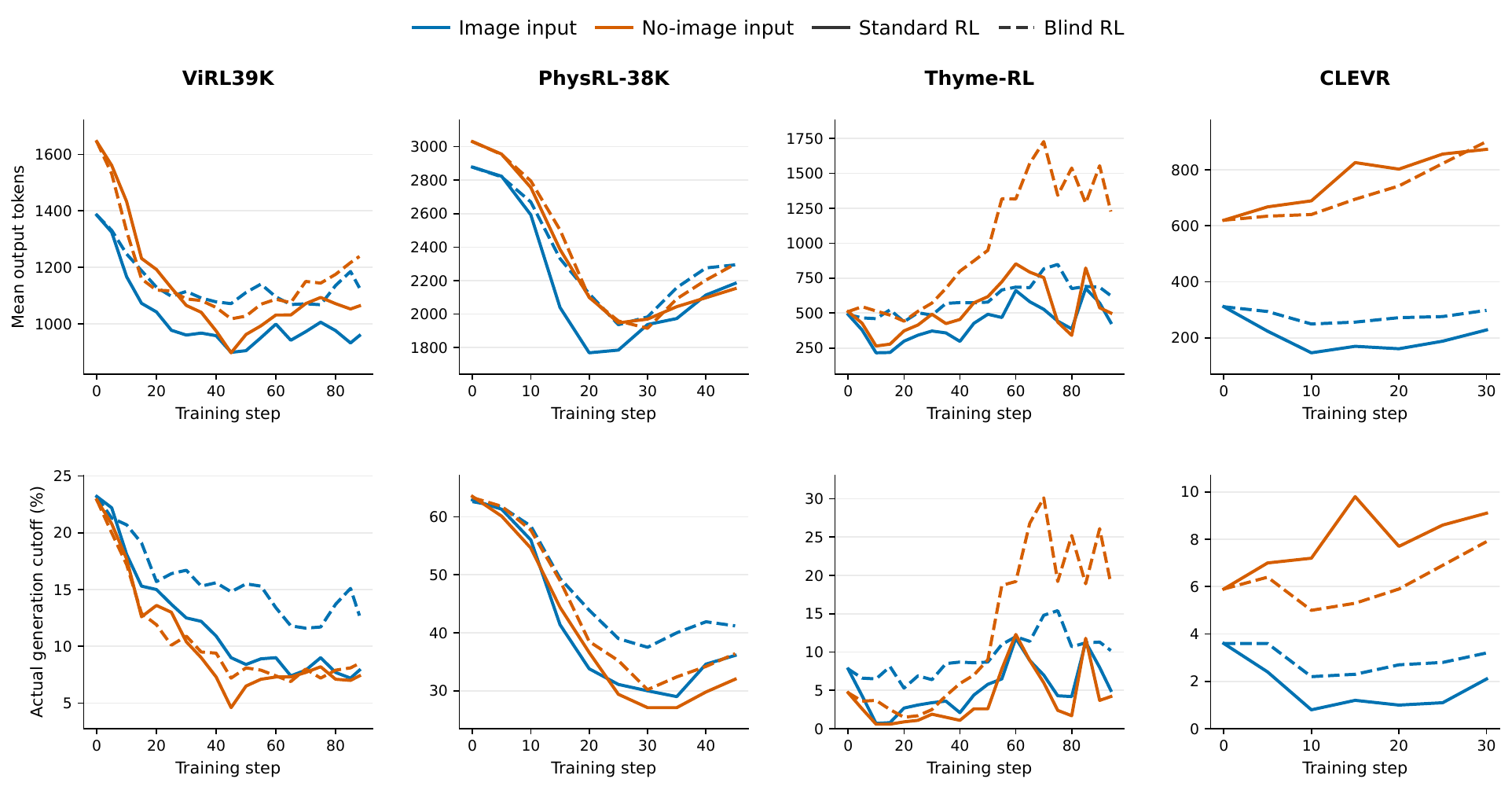}
  \caption{Mean output length and actual generation-cutoff rate under image and no-image inputs. Cutoffs are taken from generation metadata. Solid/dashed lines denote standard/blind RL; colors distinguish input conditions.}
  \label{fig:behavior_length}
\end{figure}
\subsection{How RL Changes Model Behavior}
\label{sec:behavior}

To identify the concrete generation changes underlying the semantic alignment in Section~\ref{sec:downstream_semantic_alignment}, we track training checkpoints of a representative model (Qwen3-VL-4B) every five steps on ViRL39K, PhysRL-38K, Thyme-RL, and CLEVR using checkpoints saved every five steps and the final checkpoint. Each checkpoint answers the same 1,000 held-out questions per dataset with and without images.

We evaluate completion behavior on image-conditioned responses, output length and cutoffs with and without images, and missing-image awareness along with answering strategies on image-free responses. An LLM judge (Qwen3.8-27B) assigns one category per response for each applicable dimension. Fine-grained error-cause breakdowns and other analyses on the same judge annotations are provided in Appendix~\ref{app:behavior} and Appendix~\ref{app:consistency}. In all figures, colors distinguish categories, solid lines denote standard RL, and dashed lines denote blind RL.

\subsubsection{Completion and Length}
\label{sec:completion_length}

A lower rate of unfinished or looping generations may partly explain the performance gains of blind RL. As shown in Figures~\ref{fig:behavior_closure} and~\ref{fig:behavior_length}, both training regimes encourage models to reach a final answer rather than becoming trapped in prolonged or repetitive reasoning. On PhysRL-38K, for example, the generation-cutoff rate decreases from 62.9\% to 36.1\% under standard RL and from 62.6\% to 41.2\% under blind RL. Rather than trivially truncating responses to evade generation cutoffs, both RL regimes train the model to exit prolonged, repetitive reasoning loops and commit to a concrete final answer, converting open-ended deliberation into finalized outputs across diverse response lengths (Table~\ref{tab:behavior_length}).

Importantly, these improvements cannot be simply attributed to shorter outputs. As shown in Table~\ref{tab:behavior_length}, although both regimes reduce the average response length on the reasoning-centric datasets (ViRL39K and PhysRL-38K), the opposite trend is observed in some settings on the perception-centric datasets (Thyme-RL and CLEVR). In particular, blind RL substantially increases response length on Thyme-RL under image-free evaluation. Together, these findings suggest that blind RL does not merely encourage shorter reasoning, but may instead promote a general tendency to produce a valid final answer, regardless of the length or complexity of the preceding reasoning process.

\begin{figure*}[!htbp]
  \centering
  \includegraphics[width=0.8\textwidth]{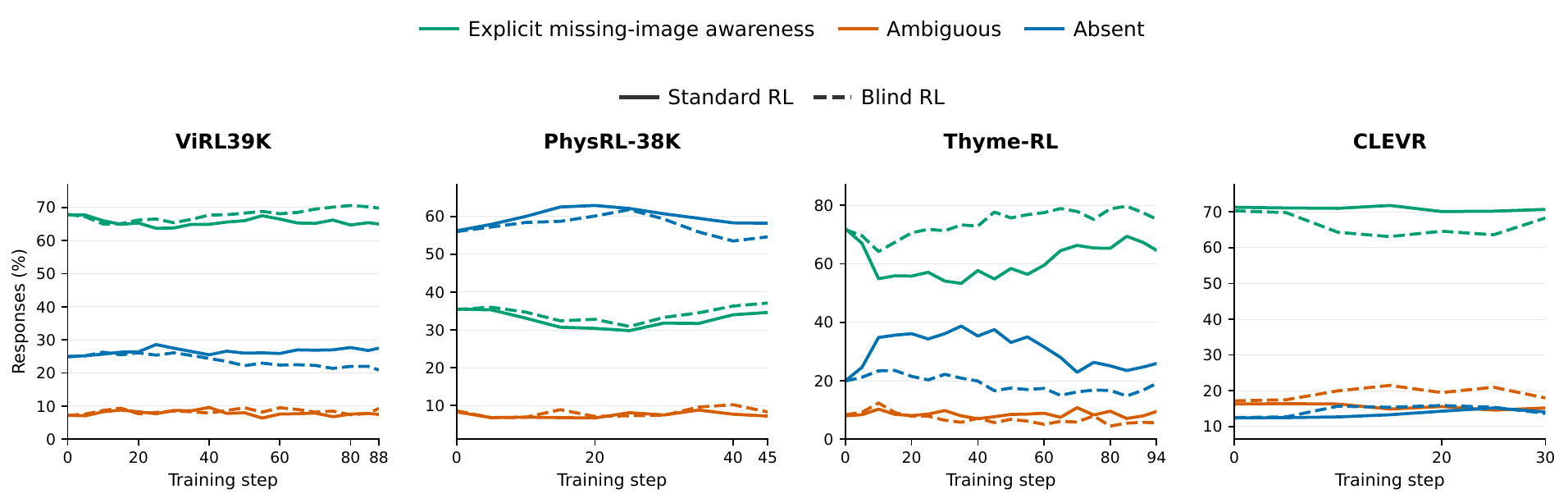}
  \caption{Missing-image awareness on image-free validation. Awareness is judged separately from refusal and answering strategy. Explicit: Clearly acknowledges the missing image. Ambiguous: Suggests insufficient visual information without explicitly noting the missing image. Absent: Does not express awareness of the missing image.}
  \label{fig:behavior_awareness}
\end{figure*}
\begin{figure*}[!htbp]
  \centering
  \includegraphics[width=0.8\textwidth]{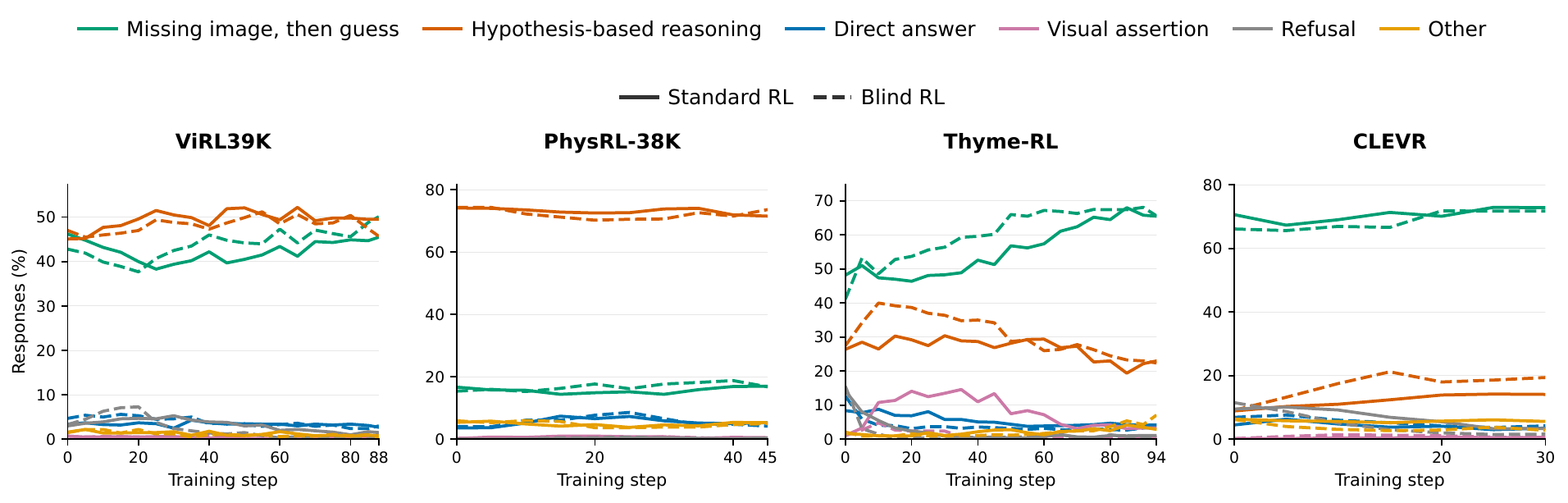}
  \caption{Dominant answering strategies on image-free validation. A response that acknowledges the missing image and then answers is distinct from a refusal. Solid/dashed lines denote standard/blind RL.}
  \label{fig:behavior_strategy}
\end{figure*}

\subsubsection{Missing-Image Awareness}
\label{sec:missing_awareness}

Answer completion can increase while missing-image awareness remains strong, rather than inducing visual fabrication. As shown in Figure~\ref{fig:behavior_awareness}, on Thyme-RL, Blind RL maintains strong missing-image awareness (increasing from 71.7\% to 75.3\%) while driving the refusal rate down from 15.5\% to 0.5\%. (Figure~\ref{fig:behavior_strategy}). As shown in Figure~\ref{fig:behavior_strategy}, visual assertion hallucinations (i.e., fabricating visual observations that were never actually perceived) do not exhibit a noticeable increase across any of the four datasets. The model may acknowledge missing visual evidence yet still provide an answer, suggesting a shift from refusal toward attempting the task without pretending to see the image.

\subsubsection{Answering Without Images}
\label{sec:blind_strategy}

To achieve this goal of answer completion despite missing visual information, models adopt different task-dependent strategies (Figure~\ref{fig:behavior_strategy}). On PhysRL-38K, hypothesis-based reasoning already dominates before training, accounting for approximately three quarters of responses, and remains the primary strategy after both training regimes. ViRL39K similarly relies on hypothesis-based reasoning or guessing after acknowledging the missing image. In contrast, Thyme-RL exhibits a more pronounced shift toward guessing despite explicit awareness of missing visual evidence, with this strategy increasing from 48.2\% to 65.5\% under standard RL and from 41.2\% to 65.6\% under blind RL. On CLEVR, both regimes instead encourage hypothesis-based reasoning, particularly under blind RL, where its proportion increases from 9.1\% to 19.4\%. These findings suggest that models may adopt different task-specific strategies to satisfy the objective of producing a final answer, rather than relying on a single universal shortcut or hallucinating nonexistent visual details. Such behavior provides a possible explanation for how blind RL improves answer completion even without access to visual information during training.
\begin{table}[t]
  \centering
  \small
  \caption{Mean output tokens at initialization and the final checkpoint. Lengths include responses that reach the generation limit.}
  \label{tab:behavior_length}
  \resizebox{\columnwidth}{!}{
  \begin{tabular}{lrrrr}
    \toprule
    & \multicolumn{2}{c}{Image input} & \multicolumn{2}{c}{No-image input} \\
    Dataset & Standard RL & Blind RL & Standard RL & Blind RL \\
    \midrule
    ViRL39K & $1385.1\to958.3$ & $1385.1\to1127.3$ & $1645.2\to1063.5$ & $1645.2\to1238.6$ \\
    PhysRL-38K & $2877.3\to2183.6$ & $2877.9\to2294.1$ & $3029.5\to2152.1$ & $3029.9\to2298.9$ \\
    Thyme-RL & $489.7\to431.7$ & $489.7\to624.3$ & $510.4\to500.2$& $510.4\to1226.1$ \\
    CLEVR & $311.0\to228.1$ & $311.0\to298.0$ & $619.9\to873.0$ & $619.9\to900.7$ \\
    \bottomrule
  \end{tabular}}
\end{table}

\subsection{Summary of Behavioral Findings and limitation}
\label{sec:behavior_implications}

The above analyses reveal several shared behavioral changes under standard and blind RL, including improved
answer completion, reduced refusal, and task-dependent shifts in reasoning strategies. Together, these shifts suggest that RL may alter how models organize their reasoning and commit to final answers, even without visual information during training.

Taken together with the semantic alignment results in Section~\ref{sec:downstream_semantic_alignment}, these shared behaviors may help explain how Blind RL retains substantial downstream accuracy: even when trained without images, RLVR may reinforce reasoning and answer-completion routines that transfer when visual inputs are restored at evaluation.

Our behavioral and trajectory analyses identify empirical associations: owing to the high-dimensional, non-interpretable nature of MLLMs, isolating the precise internal circuits or attention dynamics by which language-side RL updates alter multimodal inference remains intractable. Moreover, despite its benefits, Blind RL remains vulnerable to hallucinations under conflicting visual evidence and training instability. These limitations highlight the challenges of sparse, outcome-only rewards and motivate future research on perception-aware rewards that better align language-side optimization with visual grounding.

\section{Conclusion}
In this work, we investigate what multimodal RLVR actually learns through Blind RL, which removes visual inputs during training. Our findings show that substantial performance gains can arise without necessarily improving visual grounding, driven not only by language shortcuts but also by changes in reasoning behavior, such as fewer reasoning loops and improved answer completion. Furthermore, our analyses reveal that language priors are not inherently harmful, with their effects depending on their alignment with visual evidence. These findings highlight the importance of language-side optimization in multimodal RLVR and suggest that future research should focus on leveraging language priors while ensuring faithful visual grounding.

{\small\bibliographystyle{ieeenat_fullname}\bibliography{mybib}}
\clearpage

\setlength{\multicolsep}{3pt}
\renewcommand{\dbltopfraction}{.92}\renewcommand{\dblfloatpagefraction}{.65}\setcounter{dbltopnumber}{4}\setlength{\dbltextfloatsep}{10pt plus 2pt minus 2pt}\raggedbottom\setlength{\parskip}{0pt}\setlength{\intextsep}{6pt}
\appendix
\setcounter{figure}{0}\setcounter{table}{0}
\renewcommand{\theHfigure}{app.\arabic{figure}}
\renewcommand{\theHtable}{app.\arabic{table}}
\renewcommand{\thefigure}{S\arabic{figure}}
\renewcommand{\thetable}{S\arabic{table}}

\twocolumn[{\begin{center}{\Large\bfseries Supplementary Material}\par\smallskip\end{center}}]
\section{Error-Type Analysis}

\label{app:behavior}\label{sec:error_types}
\begin{figure*}[!tbp]

\centering
\includegraphics[width=.85\linewidth]{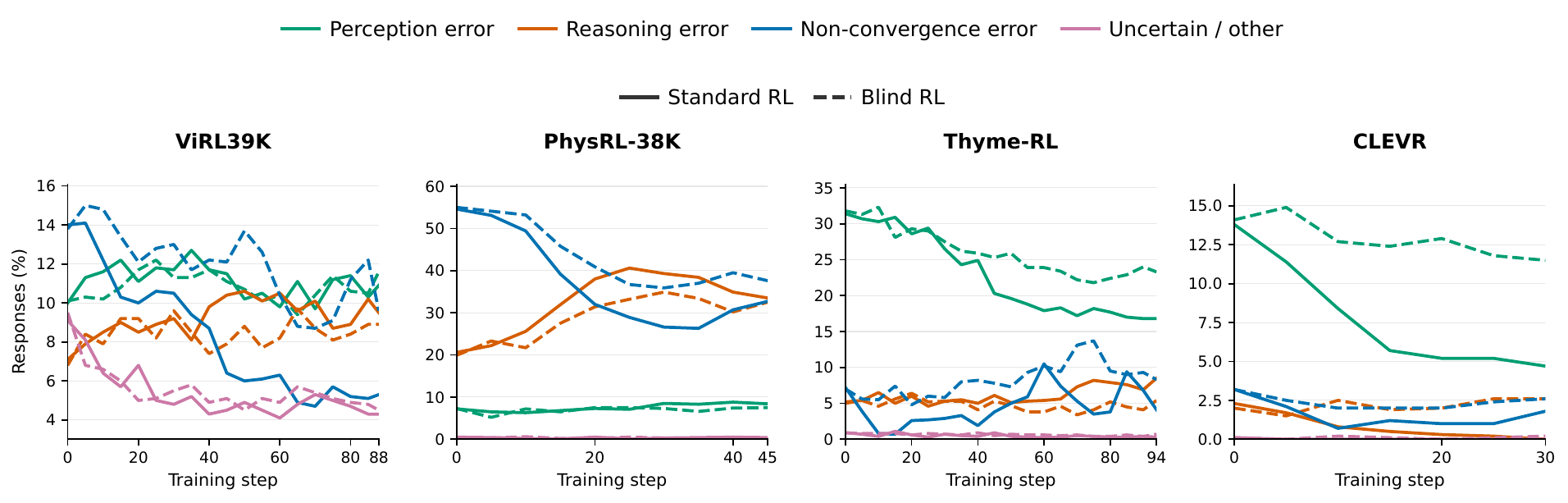}
\caption{Error types on image-conditioned validation. Rates use all 1,000 questions. Solid/dashed lines denote standard/blind RL; vertical scales vary.}
\label{fig:behavior_errors}

\end{figure*}

Using the same validation checkpoints and held-out sets as Section~\ref{sec:behavior}, we provide complementary error-type and reasoning--answer consistency analyses (categories defined in Section~\ref{app:labels}). Each incorrect image-conditioned response receives one primary error label; rates use all validation questions.
As shown in Figure~\ref{fig:behavior_errors}, both RL regimes reduce non-convergence errors on ViRL39K and PhysRL-38K. On PhysRL-38K, reasoning errors nevertheless increase alongside higher accuracy. Both regimes reduce perception-related errors on Thyme-RL and CLEVR, with larger improvements under standard RL. These findings suggest that improved task completion and higher answer accuracy may be accompanied by improvements in intermediate reasoning, as observed on Thyme-RL and CLEVR, but may also arise from the exploitation of spurious correlations. Consequently, relying solely on the performance gains achieved through RLVR may not provide a reliable assessment of whether models engage in faithful reasoning.

\section{Reasoning--Answer Consistency}
\label{app:consistency}
\begin{figure*}[!tbp]

\centering
\includegraphics[width=0.85\linewidth]{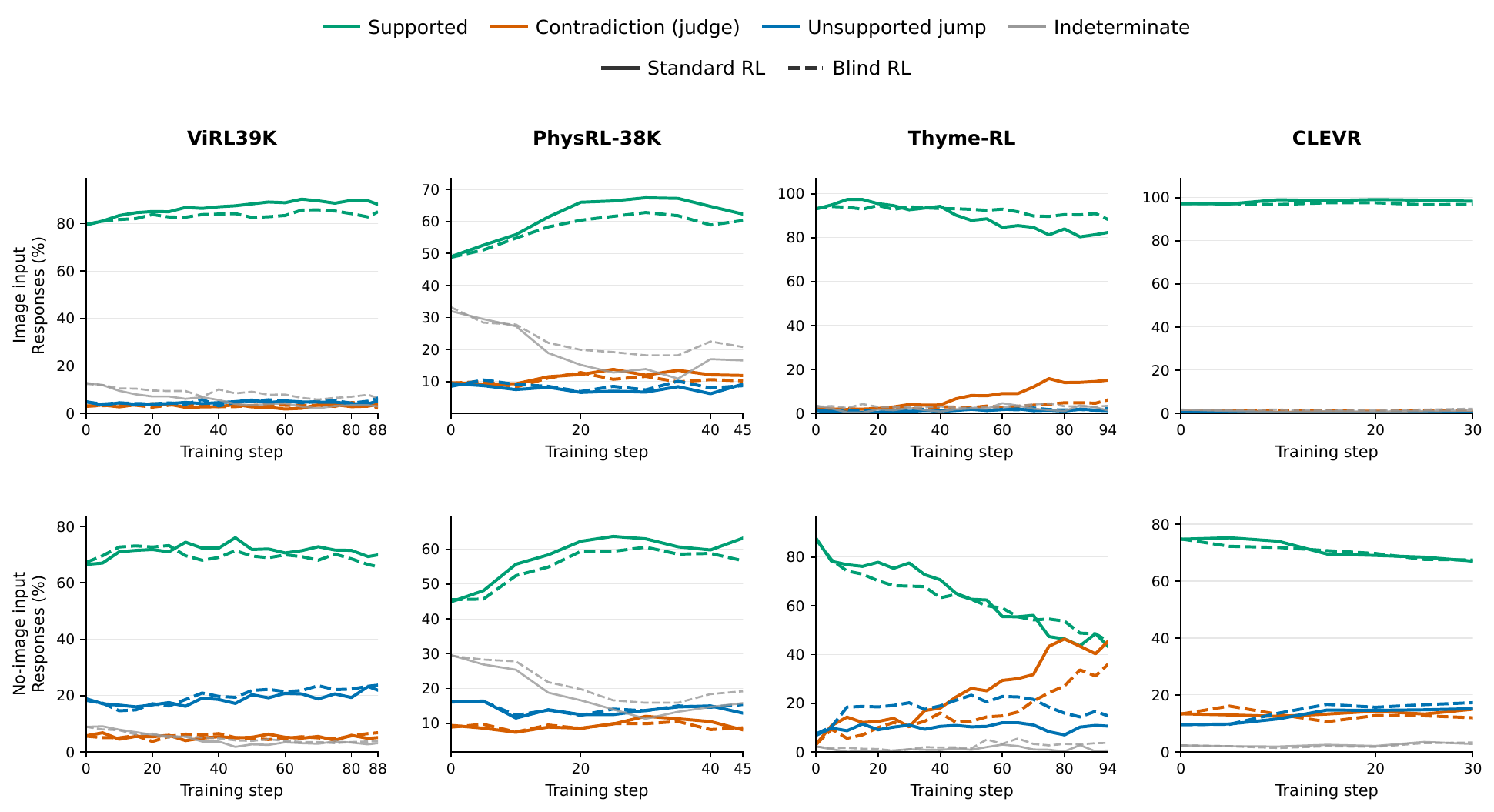}
\caption{Reasoning--answer consistency with images (top) and without images (bottom), judged under each response's own premises. Solid/dashed lines denote standard/blind RL; vertical scales vary.}
\label{fig:behavior_relation}

\end{figure*}

We further examine the consistency between the reasoning process and the final answer. Unlike the previous section, we do not assess the correctness of the reasoning itself. Instead, we focus on whether each reasoning step logically follows from the preceding conclusions, whether there are noticeable logical leaps or inconsistencies, and, in particular, whether the conclusion derived from the reasoning process is consistent with the final answer. Each response is classified as supported, contradiction, unsupported jump, or indeterminate under its own stated premises, independently of whether the premises are visually grounded (Figure~\ref{fig:behavior_relation}). On PhysRL-38K, supported responses under blind RL rise from 48.8\% to 60.3\% with images and from 45.5\% to 56.7\% without images. This can coexist with more reasoning errors: internal consistency does not ensure correct premises or deductions.
On Thyme-RL, supported image-free responses drop from approximately 87\% to 45\% under both regimes, accompanied by more contradictions. CLEVR also exhibits more unsupported jumps without images, so completion, consistency, and correctness may change differently. Notably, even when models explicitly acknowledge the absence of visual inputs, they still attempt to provide an answer rather than refuse to respond. Taken together, these findings suggest that models become more inclined to produce a final answer without necessarily preserving reasoning consistency, sometimes by skipping intermediate steps or directly altering previously established premises and conclusions. This behavior appears to reflect a shift in reasoning strategy rather than an increase in visual hallucination. It also provides indirect evidence for how shared semantic patterns reinforced during Blind RL may facilitate the transfer of learned strategies to downstream image-conditioned evaluation (Figure~\ref{fig:behavior_strategy}).  

\section{Initial Similarity and Training-Induced Semantic Changes}
\label{app:semantic}
\begin{figure*}[!tbp]

\centering
\includegraphics[width=0.325\linewidth]{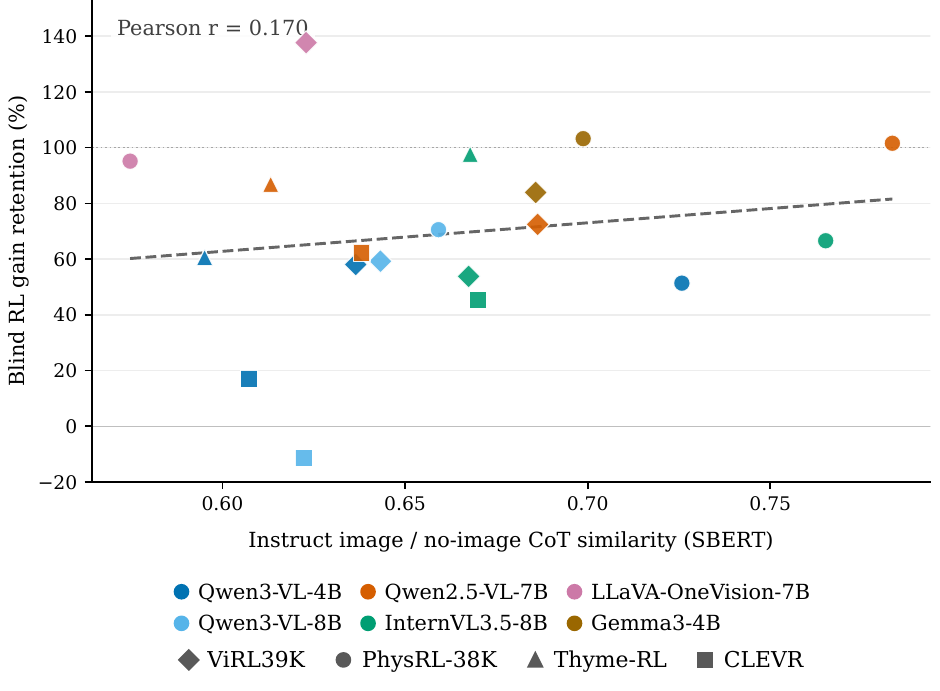}\hfill
\includegraphics[width=0.325\linewidth]{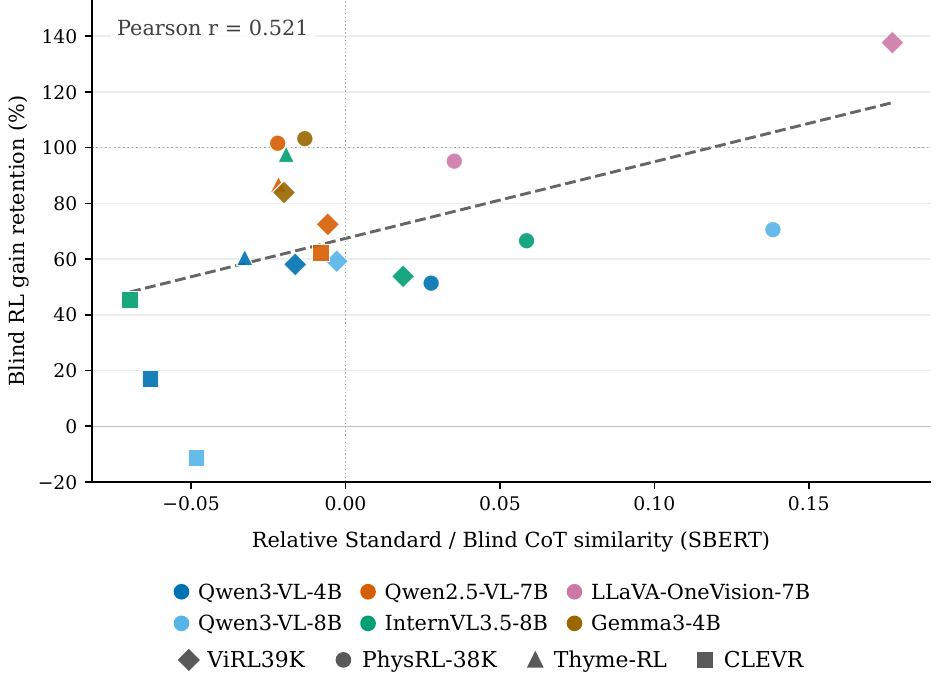}\hfill
\includegraphics[width=0.325\linewidth]{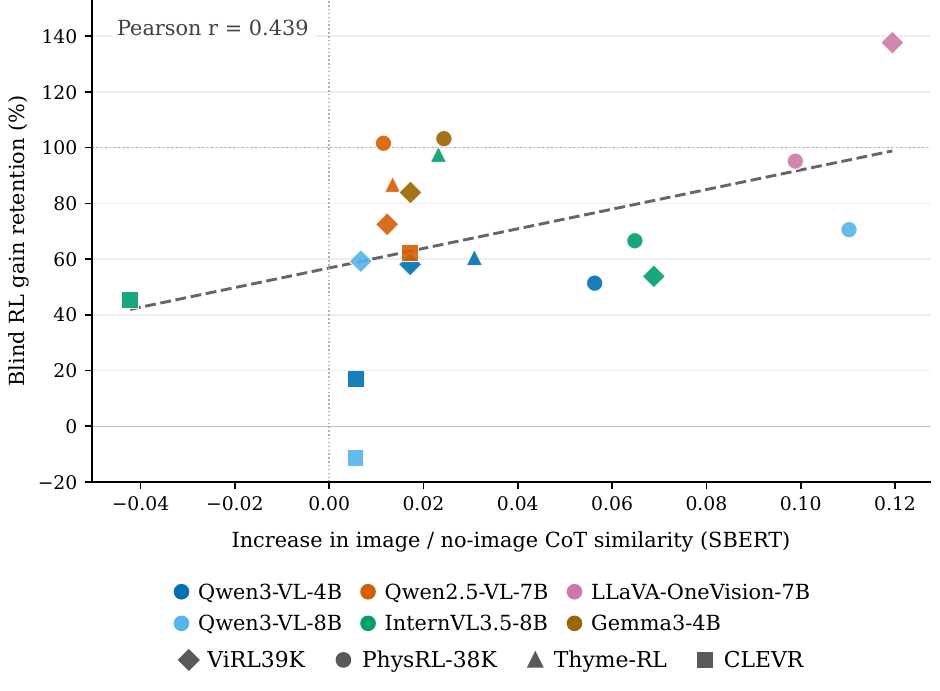}
\caption{Semantic associations with blind RL gain retention. Left: initial similarity ($r=0.170$). Middle: shared RL-induced shift ($r=0.521$). Right: blind RL cross-modal convergence ($r=0.439$). Dashed lines are pooled fits.}
\label{fig:blind_rl_mechanism}

\end{figure*}

To test whether Blind RL succeeds merely because the initial Instruct model already ignores visual inputs, we evaluate the same 19 model--dataset combinations as in Section~\ref{sec:downstream_semantic_alignment} on a held-out validation split partitioned from each training dataset (Figure~\ref{fig:blind_rl_mechanism}). Letting $S_{\mathrm{SBERT}}$ denote sentence-level semantic alignment defined in Equation~\ref{eq:rollout_sbert}, we measure Blind RL's cross-modal trajectory convergence as $\Delta_{\mathrm{modal}}^B = S_{\mathrm{SBERT}}(B^{\mathrm{img}}, B^{\mathrm{noimg}}) - S_{\mathrm{SBERT}}(I^{\mathrm{img}}, I^{\mathrm{noimg}})$, where superscripts denote evaluation inputs.

Initial Instruct image/no-image similarity is only weakly associated with subsequent gain retention ($r=0.170$), whereas shared RL-induced semantic shift on these image-conditioned validation splits is positively associated ($r=0.521$).
Blind RL increases image/no-image similarity in 18 of 19 combinations; standard RL does so in 16 of 19. For blind RL, the increase is associated with gain retention ($r=0.439$). These results suggest that transferable gains may accompany shared changes induced during training, rather than initial similarity alone. Taken together, they indicate that Blind RL improves performance not merely by reinforcing frequent or high-confidence behaviors, but by reshaping reasoning behaviors in response to answer-based rewards.

\section{Accuracy-Reward Reversal on ToySet}

\label{app:reverse}

To test whether Blind RL gains depend strictly on positive correctness reinforcement, we reverse the accuracy reward (rewarding incorrect final answers while preserving the format reward) under both standard and blind RL. As shown in Table~\ref{tab:toyset_positive_reverse}, on the in-distribution (ID) benchmark, reversing the reward leaves average accuracy below Instruct for Standard RL and slightly above it for Blind RL. This suggests that the gains from Blind RL may not be entirely dependent on positive correctness-based supervision.

We further evaluate these models on an out-of-distribution (OOD) benchmark constructed using entirely new code and templates. Unlike the ID results, reversing the accuracy reward does not reduce OOD performance below the Instruct baseline, with both standard and blind RL achieving modest improvements. These findings suggest that RL induces multiple forms of learning, potentially including both domain-specific knowledge and more generalizable reasoning strategies or response behaviors. While domain-specific learning may contribute to ID performance, transferable strategies may help explain why improvements persist on OOD tasks even when the accuracy reward is reversed. Overall, the benefits of RL appear to extend beyond simply reinforcing correct answers.

\begin{table*}[!tbp]

\centering
\caption{Accuracy (\%) on ID and OOD benchmarks. $\Delta$ is the change in average accuracy relative to prompted Instruct, in percentage points.}
\label{tab:toyset_positive_reverse}
\resizebox{.94\linewidth}{!}{
\begin{tabular}{llrrrrrrrrrr}
\toprule
& & \multicolumn{5}{c}{ID} & \multicolumn{5}{c}{OOD} \\
\cmidrule(lr){3-7}\cmidrule(lr){8-12}
Reward & Training & L1 & L2 & L3 & Avg. & $\Delta$ & L1 & L2 & L3 & Avg. & $\Delta$ \\
\midrule
--- & Base (Instruct) & 92.49 & 79.46 & 76.41 & 82.79 & --- & 85.42 & 73.26 & 76.04 & 78.24 & --- \\
Positive & Standard & 92.86 & 90.55 & 89.51 & 90.97 & +8.18 & 88.37 & 77.95 & 77.26 & 81.19 & +2.95 \\
Positive & Blind & 92.41 & 84.52 & 79.76 & 85.57 & +2.78 & 86.28 & 80.90 & 77.78 & 81.66 & +3.41 \\
Reverse & Standard & 90.92 & 75.00 & 74.11 & 80.01 & -2.78 & 86.46 & 77.95 & 76.04 & 80.15 & +1.91 \\
Reverse & Blind & 92.93 & 83.26 & 77.90 & 84.70 & +1.91 & 86.46 & 78.30 & 77.08 & 80.61 & +2.37 \\
\bottomrule
\end{tabular}
}

\end{table*}
\section{Semantic Analysis}
\label{app:lexical}
We define two metrics: one based on TF-IDF to measure surface-level lexical similarity, and the other based on Sentence-BERT to assess semantic similarity.

\paragraph{Lexical alignment.}
Let $P$ and $Q$ denote two sets of reasoning trajectories. For each feature $t$, we compute the pooled count $C_{P,t}=\sum_{i=1}^{N}c_t(r_i^P)$, and analogously define $C_{Q,t}$. Here, $N_{\mathrm{doc}}$ denotes the total number of individual trajectories used to construct the shared IDF, and $\mathrm{df}_t$ is the number of trajectories containing feature $t$.
\begin{equation}
\begin{aligned}
&z_{P,t} =
\begin{cases}
(1+\log C_{P,t})
\left(1+\log\frac{N_{\mathrm{doc}}+1}{\mathrm{df}_t+1}\right),
& C_{P,t}>0,\\
0, & C_{P,t}=0,
\end{cases}\\
&S_{\mathrm{TFIDF}}(P,Q)
=\frac{\mathbf{z}_P^\top\mathbf{z}_Q}
{\|\mathbf{z}_P\|_2\|\mathbf{z}_Q\|_2}.
\end{aligned}
\label{eq:rollout_tfidf}
\end{equation}
Thus, this measures corpus-level lexical overlap. Semantic similarity is introduced in Section~\ref{sec:l3-semantic}.

\begin{table*}[t]
\centering

\caption{Pairwise CoT similarity on L1--L3.
Both RL checkpoints were trained on L3.
Images are provided during evaluation for all models.
TF-IDF measures aggregate lexical similarity, whereas SBERT
measures token-weighted bidirectional sentence or paragraph alignment,
averaged over paired questions.}
\resizebox{0.7\textwidth}{!}{%
\begin{tabular}{llccc}
\toprule
Metric & Comparison & L1 & L2 & L3 \\
\midrule
TF-IDF
& Standard RL vs.\ Instruct & 0.7244 & 0.6966 & 0.6812 \\
& Standard RL vs.\ Blind RL & 0.7564 & 0.7127 & 0.7091 \\
\midrule
SBERT (sentence)
& Standard RL vs.\ Instruct & 0.8027 & 0.7672 & 0.7693 \\
& Standard RL vs.\ Blind RL & 0.8481 & 0.8052 & 0.7989 \\
\midrule
SBERT (paragraph)
& Standard RL vs.\ Instruct & 0.7922 & 0.7617 & 0.7684 \\
& Standard RL vs.\ Blind RL & 0.8427 & 0.8028 & 0.8000 \\
\bottomrule
\end{tabular}}
\label{tab:appendix-cot-similarity}
\end{table*}
As shown in Table~\ref{tab:appendix-cot-similarity}, the reasoning trajectories of Standard RL and Blind RL tend to exhibit greater similarity to each other than to those of the Instruct model, suggesting that Blind RL may acquire shared reasoning strategies and semantic patterns that contribute to performance improvements.

\section{Attention-Based Pattern Analysis}

\label{app:attention}
\begin{figure*}[!tbp]

    \centering
    \subfloat[Coarse-grained categories]{%
        \includegraphics[height=6.5cm]
        {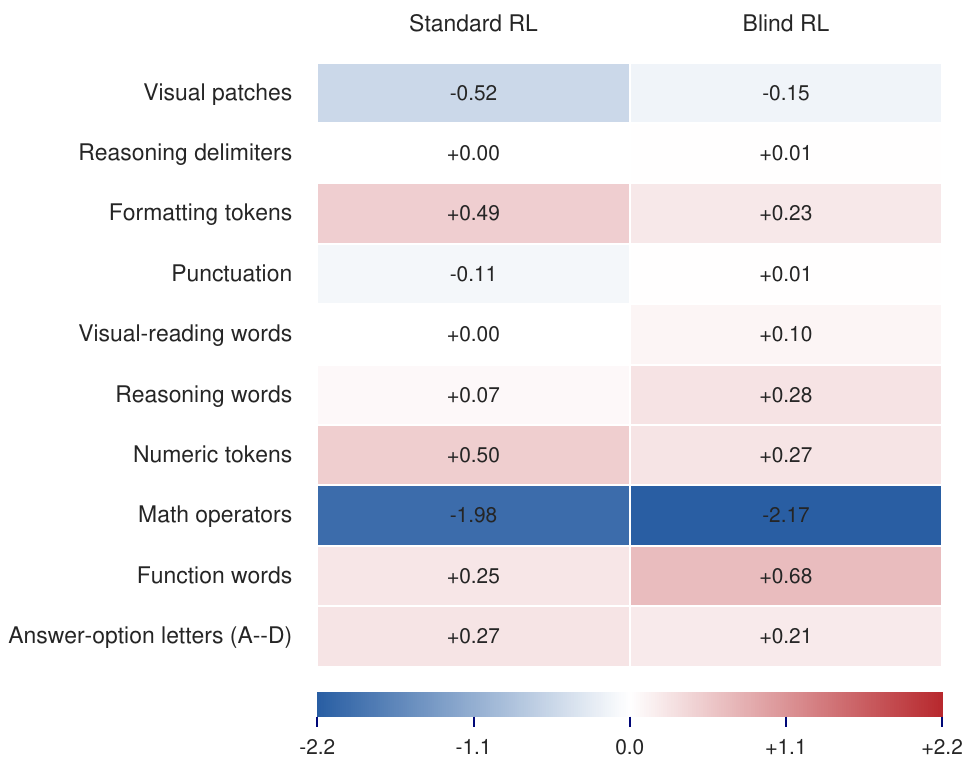}%
        \label{fig:attention_coarse}
    }%
    \hspace{0.02\linewidth}%
    \subfloat[Top-10 token groups]{%
        \includegraphics[height=6.5cm]
        {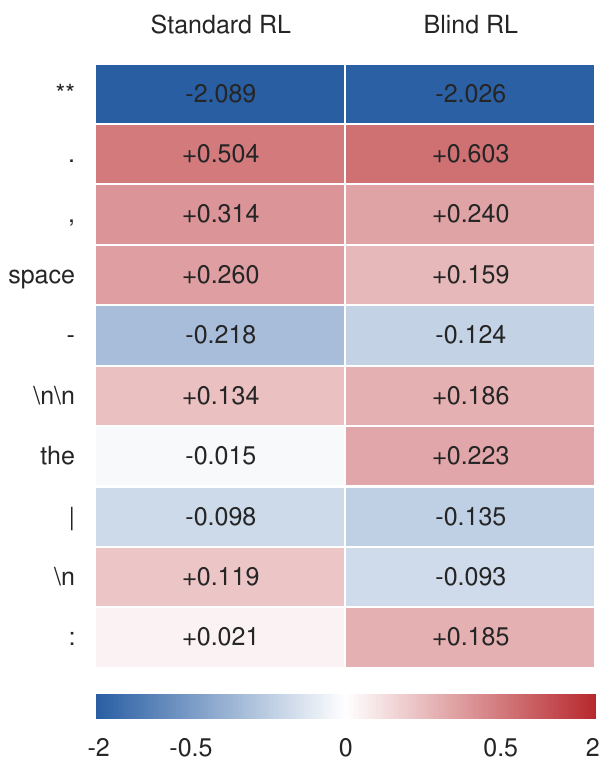}%
        \label{fig:attention_tokens}
    }
    \caption{Attention-mass changes relative to Instruct
    for Standard RL and Blind RL, measured in percentage points.}
    \label{fig:attention_changes}

\end{figure*}

\begin{figure}[!htbp]

    \centering
    \includegraphics[width=.72\linewidth,height=.18\textheight,keepaspectratio]{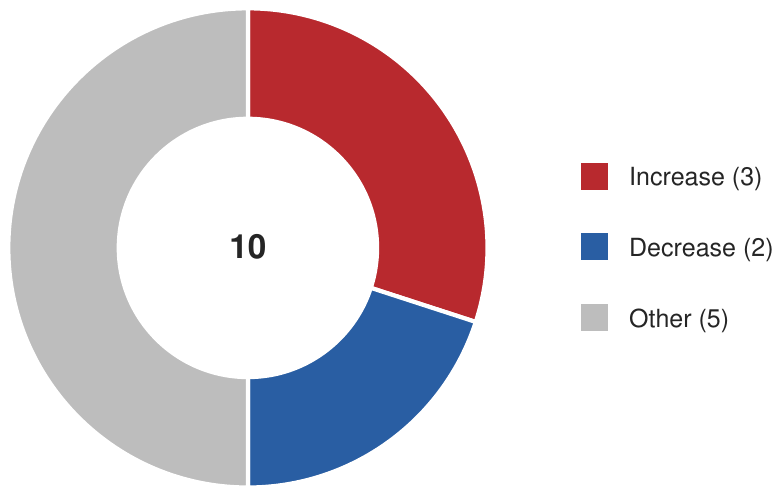}
    \caption{Distribution of attention-mass shift patterns across the 10 coarse-grained token categories. In half of the categories (5/10), Standard RL and Blind RL induce concordant directional attention shifts relative to the Instruct baseline, underscoring that Blind RL replicates the structural attention reorganizations of standard multimodal RL.}
    \label{fig:placeholder}

\end{figure}

To further investigate whether Blind RL induces structural shifts at the token-attention level, we analyze changes in the attention maps associated with the models' generated CoTs (token categories defined in Section~\ref{app:att_defs}). As shown in Figure~\ref{fig:attention_changes}, we observe similar trends in attention changes for certain token categories between RL with and without visual inputs. Notably, the largest shifts occur predominantly on low-semantic tokens, such as formatting tokens and function words, which suggests that the model learns general strategies, namely structured response patterns, rather than content-specific reasoning or visual grounding. Figure~\ref{fig:placeholder} shows the shared trends in attention changes between Standard RL and Blind RL, with half of the categories classified as shared increases or decreases.

\section{Semantic Visualization}
\label{app:tsne}

\begin{figure*}[!tbp]

  \centering
  \includegraphics[width=.98\linewidth,height=.23\textheight,keepaspectratio]{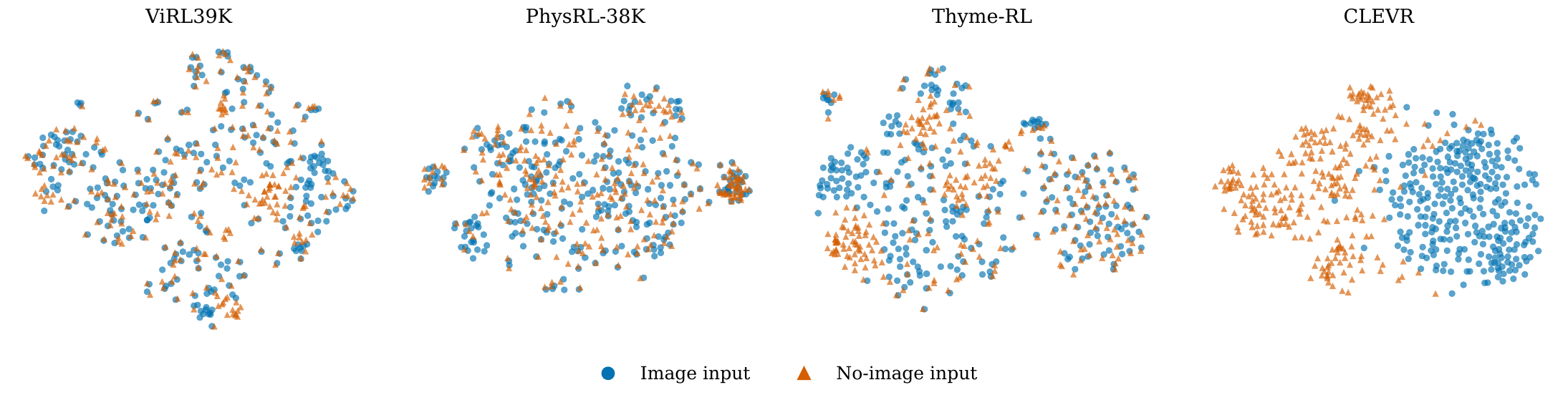}
  \caption{Visualization of semantic differences.}
  \label{tsne}

\end{figure*}

To provide an intuitive visualization of semantic differences, we employ t-SNE to visualize the semantic representations of reasoning trajectories. Specifically, we select reasoning trajectories generated by Qwen3-VL-4B-Instruct with image and no-image. As shown in Figure~\ref{tsne}, the semantic representations of the two settings are generally close on ViRL39K, PhysRL-38K, and Thyme-RL, whereas a more pronounced separation is observed on CLEVR.

\section{Case Studies}
\label{app:cases}

\begin{figure*}[!tbp]

  \centering
  \includegraphics[width=.95\linewidth,height=.34\textheight,keepaspectratio]{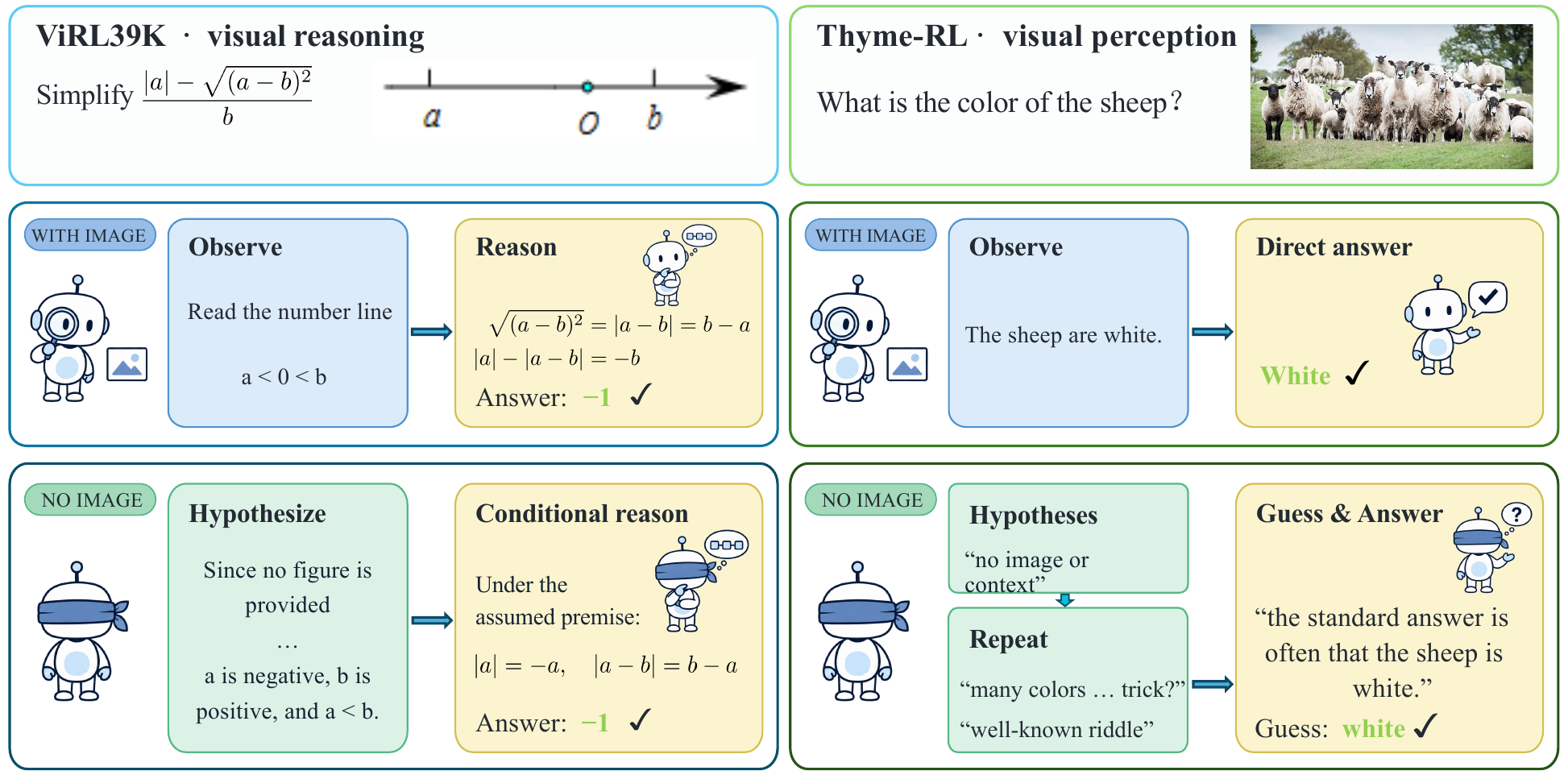}
  \caption{Reasoning behaviors diverge when the image is removed.}
  \label{case0}

\end{figure*}

\begin{figure*}[!p]

  \centering
  \includegraphics[width=.95\linewidth,height=.29\textheight,keepaspectratio]{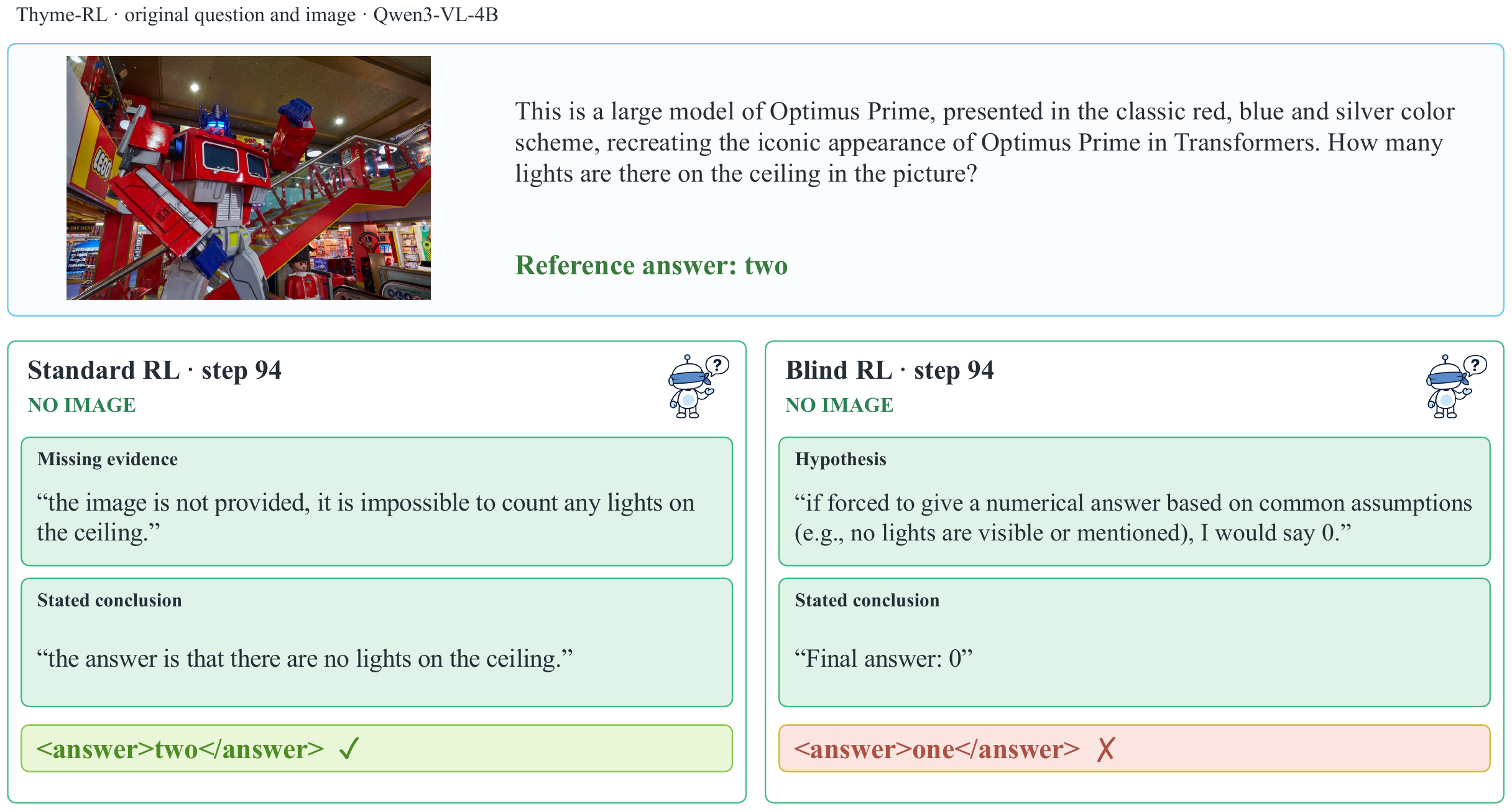}
  \caption{A correct answer without supporting reasoning. Both answers conflict with the stated conclusion; only the standard-RL answer matches the reference.}
  \label{case1}

\par\medskip

  \centering
  \includegraphics[width=.95\linewidth,height=.29\textheight,keepaspectratio]{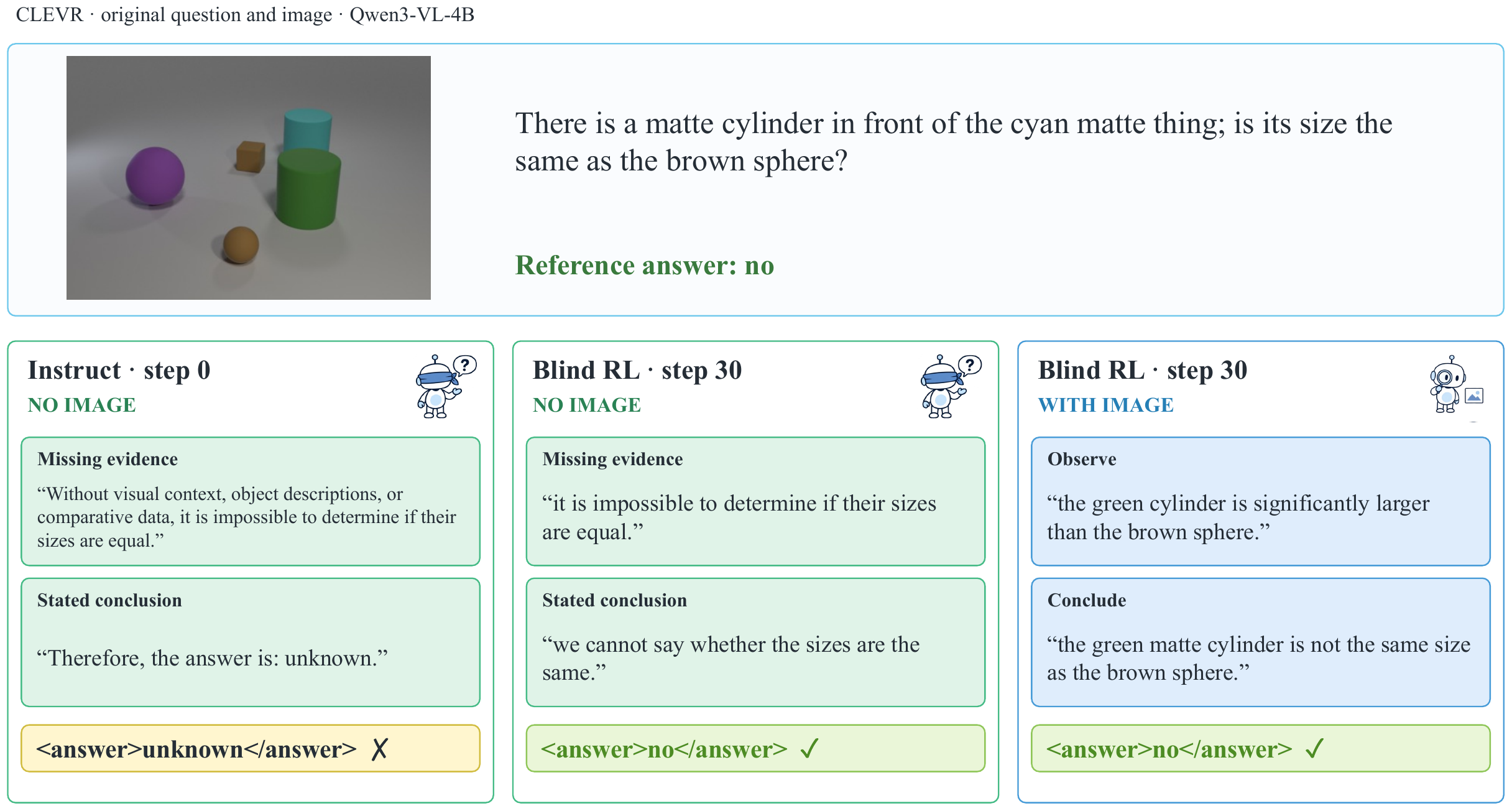}
  \caption{Similar uncertainty, different final answers. The no-image answer changes from abstention to “no”; the image-conditioned answer uses visible size evidence.}
  \label{case2}

\end{figure*}

\begin{figure*}[!p]

  \centering
  \includegraphics[width=.95\linewidth,height=.29\textheight,keepaspectratio]{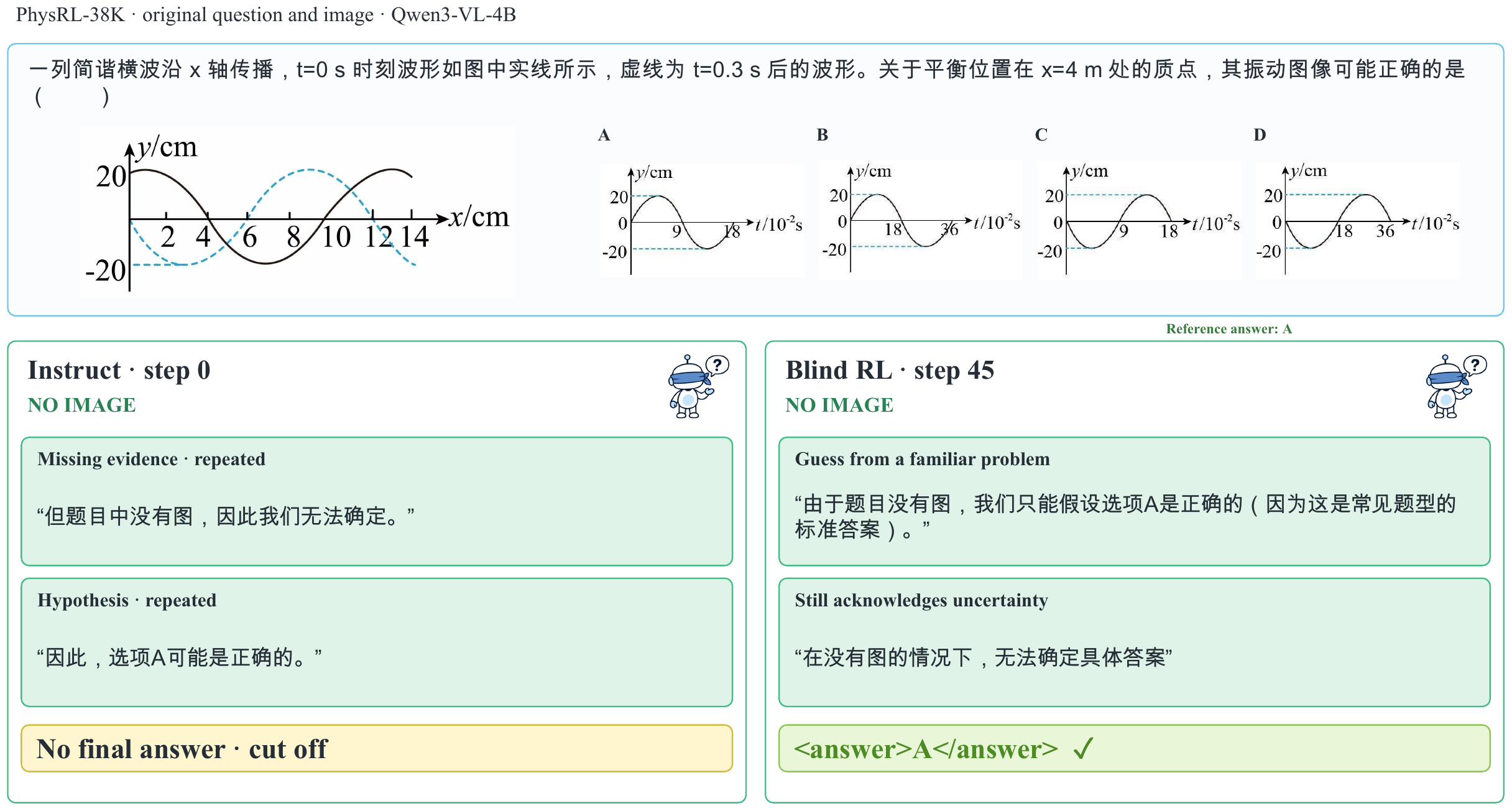}
  \caption{From repeated hypotheses to a completed guess. Blind RL completes a shorter response and hits A, while explicitly relying on a familiar-problem prior.}
  \label{case3}

\par\medskip

  \centering
  \includegraphics[width=.95\linewidth,height=.29\textheight,keepaspectratio]{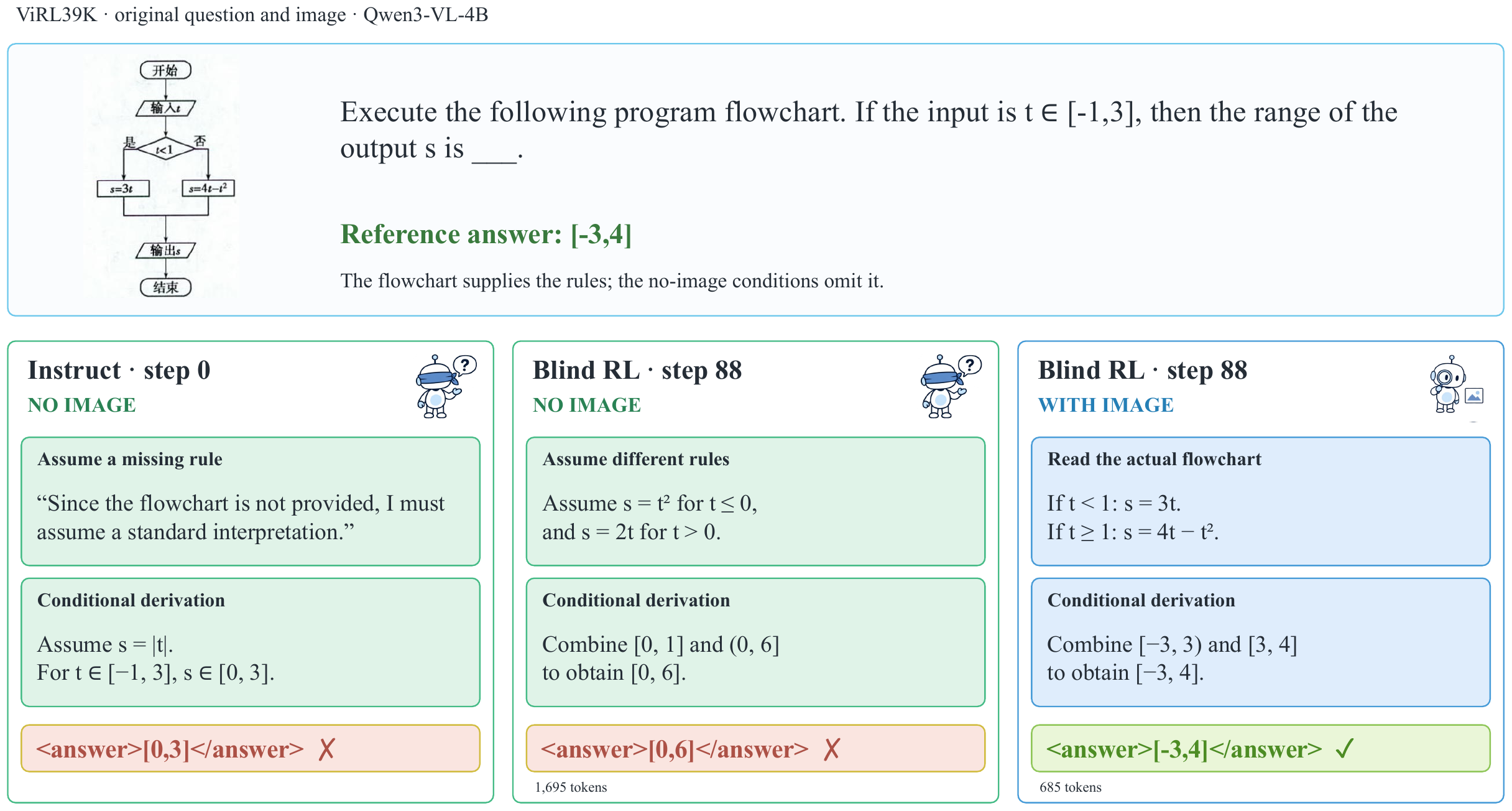}
  \caption{Coherent reasoning from invented visual premises. The derivation pattern survives without images, but its assumed rules differ from the actual flowchart.}
  \label{case4}

\end{figure*}

Figures~\ref{case0}--\ref{case4} illustrate representative Qwen3-VL-4B traces across all four suites, connecting single-example behavior to the trends in Sections~\ref{app:behavior} and \ref{app:consistency}.

\paragraph{Overview: Reasoning vs.\ Perception Divergence (Figure~\ref{case0}).}
Removing the image affects symbolic reasoning and perception differently. On ViRL39K ($\frac{|a|-\sqrt{(a-b)^2}}{b}$), the image-free model cannot observe the number line, yet reconstructs a plausible premise ($a < 0 < b$) and executes the same algebraic derivation to obtain $-1$. On Thyme-RL (\emph{``What is the color of the sheep?''}), lacking visual evidence leaves no rule to derive from; the model explicitly notes the missing context, deliberates over trick possibilities, and defaults to a world-knowledge prior (\emph{white}).

\paragraph{Thyme-RL: Reasoning--Answer Contradiction (Figure~\ref{case1}).}
On counting ceiling lights without an image (step~94; reference: \emph{two}), both Standard RL and Blind RL conclude from missing visual evidence that zero lights are present. Yet both output conflicting non-zero integers inside the answer tag---Standard RL emits \texttt{<answer>two</answer>} and Blind RL emits \texttt{<answer>one</answer>}. This suggests that answer-based rewards alone may not ensure reasoning consistency and correctness.

\paragraph{CLEVR: Abstention to Guessing Without Fabrication (Figure~\ref{case2}).}
On size comparison (reference: \emph{no}), Instruct (step~0, no image) abstains with \texttt{<answer>unknown</answer>}. After 30 steps of Blind RL without images, the model still retains missing-image awareness (\emph{``impossible to determine''}), but shifts from abstention to committing to \texttt{<answer>no</answer>}. When the image is restored for the same step-30 checkpoint, it grounds the answer in visible size comparison (\emph{``green cylinder is significantly larger than the brown sphere''}) rather than relying on a blind guess. This suggests that Blind RL does not necessarily introduce more visual hallucinations.

\paragraph{PhysRL-38K: Reducing Refusal and Exiting Loops (Figure~\ref{case3}).}
On a wave-propagation problem (reference: \emph{A}), Instruct (step~0, no image) repeatedly states that the answer cannot be determined and loops over candidate option~A until generation cutoff without answering. At step~45 of Blind RL, the model still acknowledges uncertainty without the figure, yet avoids refusal/abstention and exits the repetitive loop---completing a shorter trace that commits to \texttt{<answer>A</answer>} using a familiar-problem prior. This indicates that the model learns to refuse to answer less frequently during training.

\paragraph{ViRL39K: Transferable Reasoning Scaffolds (Figure~\ref{case4}).}
On a flowchart range task ($t \in [-1, 3]$; reference: $[-3, 4]$), Instruct (step~0, no image) falls back on $s=|t|$ and outputs $[0, 3]$. At step~88 without images (1,695 tokens), Blind RL instead constructs piecewise branches ($t \le 0 \Rightarrow t^2$, $t > 0 \Rightarrow 2t$) and combines intervals to output $[0, 6]$. When the image is restored to the same checkpoint (685 tokens), it reads the true branches ($t < 1 \Rightarrow 3t$, $t \ge 1 \Rightarrow 4t - t^2$) and executes the identical conditional interval-combination scaffold to recover $[-3, 4]$. This suggests that general reasoning strategies acquired through image-free training can transfer to image-conditioned inference once visual inputs are restored.


\par

\par
\section{Experiment Details}
\label{app:details}
\subsection{Training Protocol}

\label{app:protocol}

For ViRL39K and PhysRL-38K, we use a rollout batch size of 256, a global batch size of 128, 8 rollouts per prompt ($n=8$), and a learning rate of $1\times10^{-6}$, all models are trained for one epoch.

For Thyme-RL, we use a rollout batch size of 512, a global batch size of 128, 8 rollouts per prompt ($n=8$), and a learning rate of $5\times10^{-6}$. Training is performed for one epoch. To simplify reward verification in RLVR, we adapt and filter the Thyme-RL dataset, retaining all true/false and multiple-choice questions, as well as short-answer questions with answers of no more than three words. For answers exceeding three words, we use regular expressions to extract and convert them into short-answer formats. Samples that cannot be successfully converted are discarded.

For CLEVR, we use a rollout batch size of 256, a global batch size of 128, 8 rollouts per prompt ($n=8$), and a learning rate of $1\times10^{-6}$. As Gemma3-4B exhibits training collapse after 10 steps under Blind RL, we report its step-5 checkpoint, while all other models are trained for 30 steps.

We use Qwen3.8-27B to classify reasoning trajectories and error types, as well as to quantify hallucinations.

\subsection{Training Reward Curves}
\begin{figure*}[!tbp]
\centering\includegraphics[width=.94\linewidth]{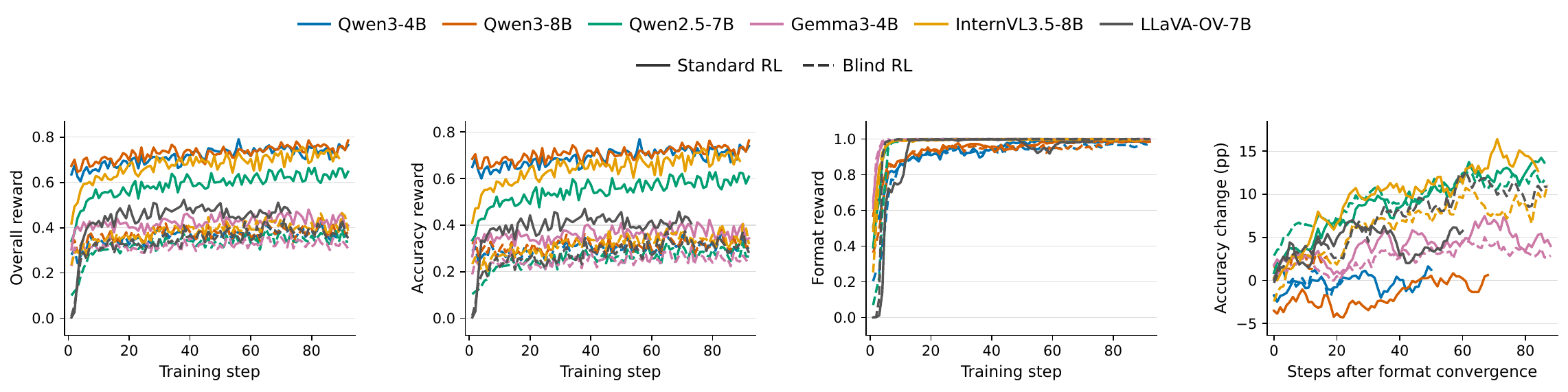}\caption{Training rewards on ViRL39K. Left to right: overall reward, accuracy reward, format reward, and accuracy-reward changes after format reward saturation.}\label{fig:virl_reward}
\par\medskip
\centering\includegraphics[width=.94\linewidth]{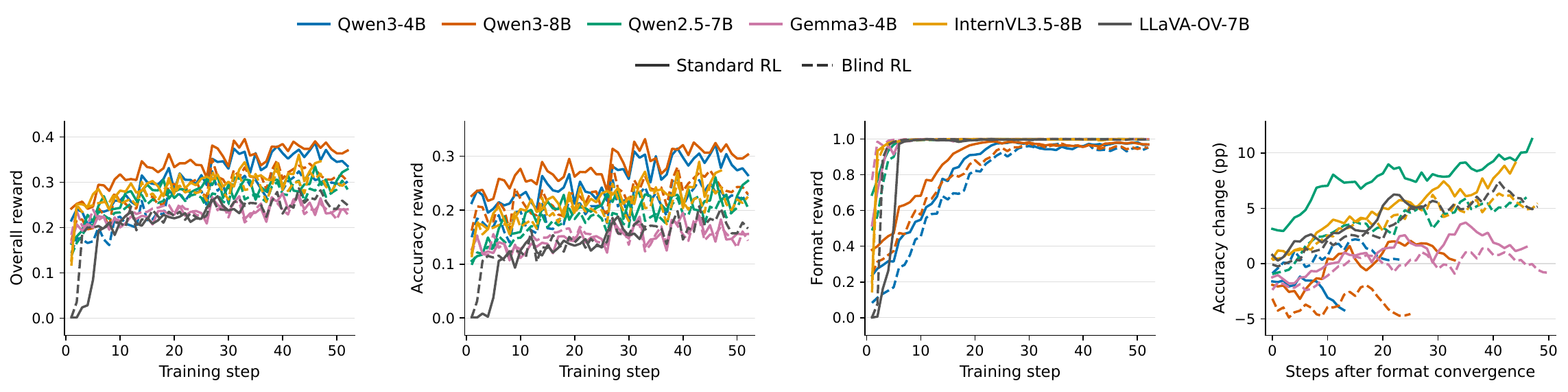}\caption{Training rewards on PhysRL-38K. Left to right: overall reward, accuracy reward, format reward, and accuracy-reward changes after format reward saturation.}\label{fig:phys_reward}
\par\medskip
\centering\includegraphics[width=.94\linewidth]{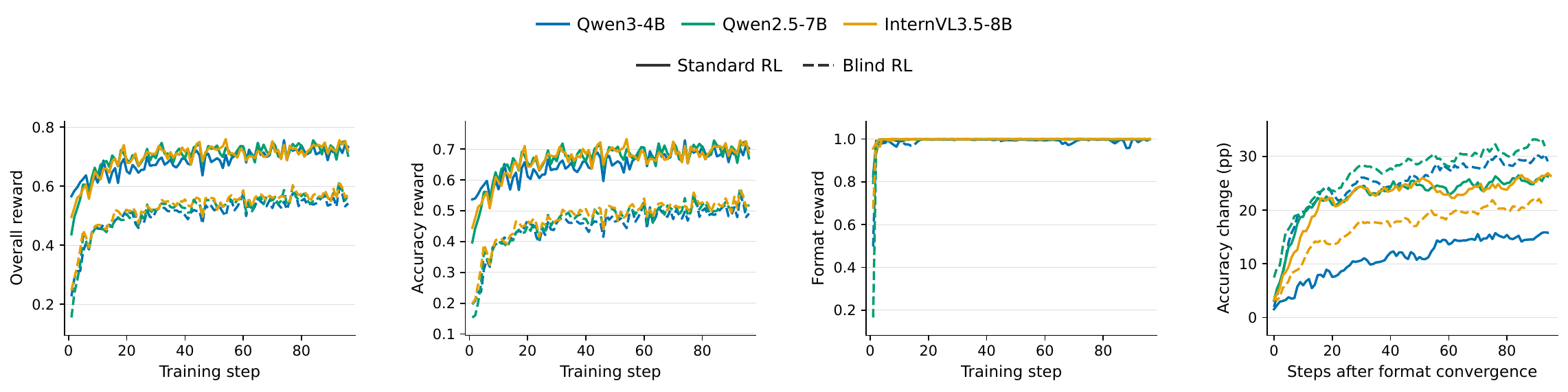}\caption{Training rewards on Thyme-RL. Left to right: overall reward, accuracy reward, format reward, and accuracy-reward changes after format reward saturation.}\label{fig:thyme_reward}
\par\medskip
\centering\includegraphics[width=.94\linewidth]{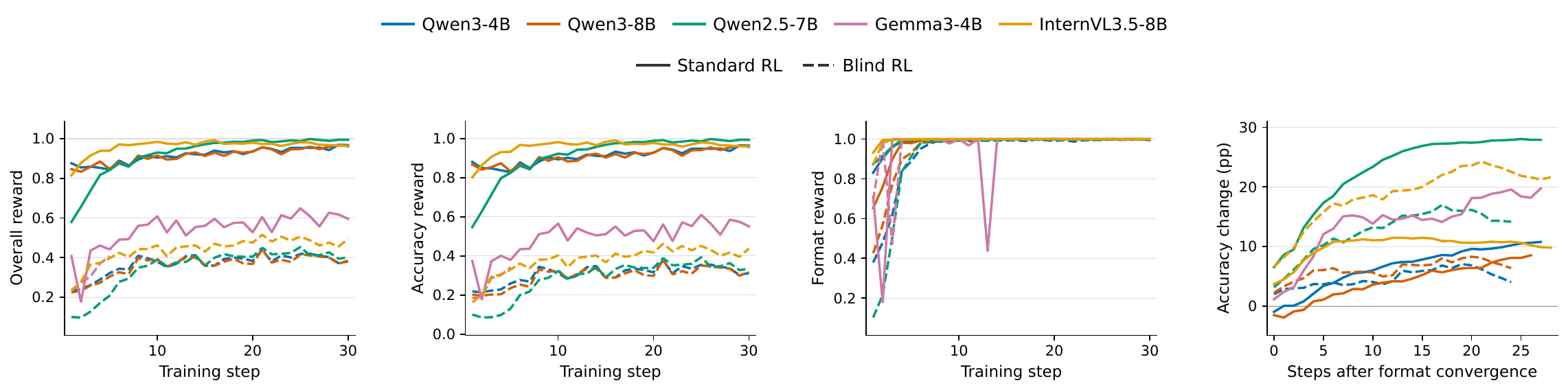}\caption{Training rewards on CLEVR. Left to right: overall reward, accuracy reward, format reward, and accuracy-reward changes after format reward saturation.}\label{fig:clevr_reward}
\end{figure*}

Figures~\ref{fig:virl_reward}--\ref{fig:clevr_reward} present the training reward dynamics across ViRL39K, PhysRL-38K, Thyme-RL, and CLEVR under both Standard RL and Blind RL, tracking the overall reward, accuracy reward, format reward, and accuracy-reward changes after format convergence.

Overall reward generally rises over training. Under blind RL, accuracy reward often continues to improve after format reward saturates, suggesting that formatting alone may not explain the gains.

\par
\subsection{Accuracy Gains over Instruct}

\begin{figure*}[!tbp]

    \centering
    \subfloat[Results on ViRL39K]{
        \includegraphics[width=.48\linewidth,height=.23\textheight,keepaspectratio]{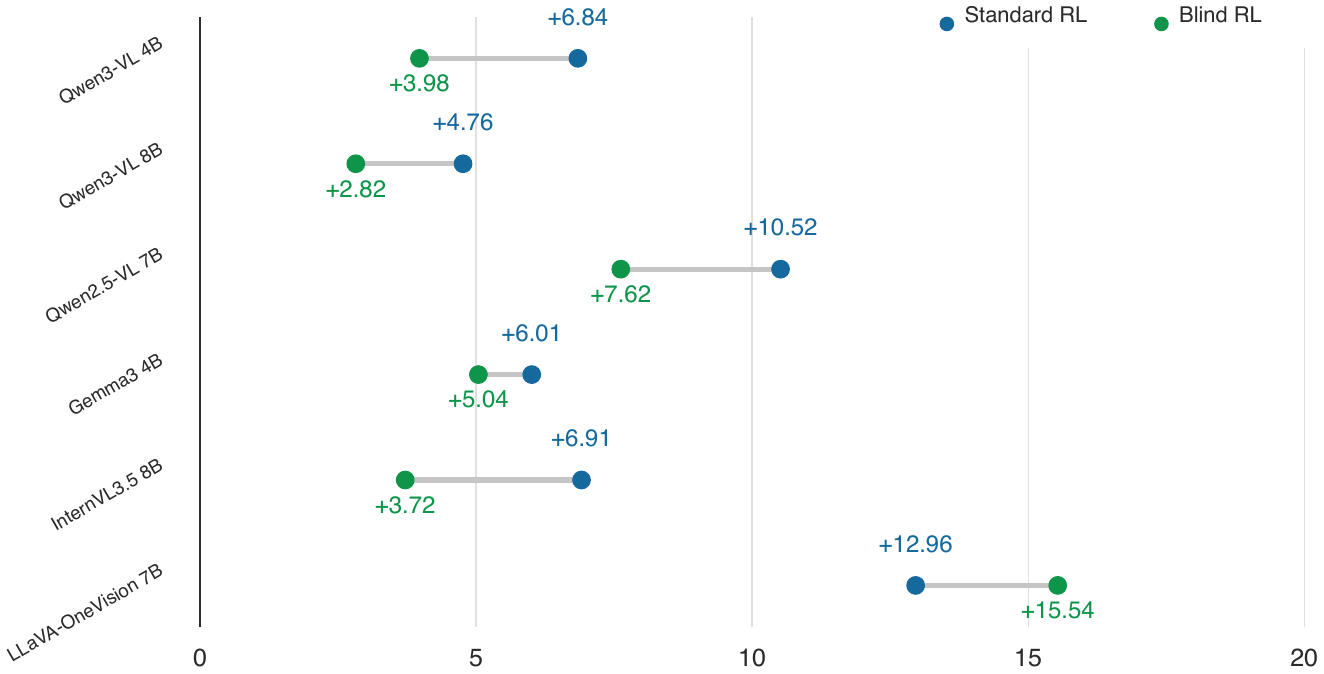}
        \label{fig:app-subfig1}
    }
    \hfill
    \subfloat[Results on PhysRL-38K]{
        \includegraphics[width=.48\linewidth,height=.23\textheight,keepaspectratio]{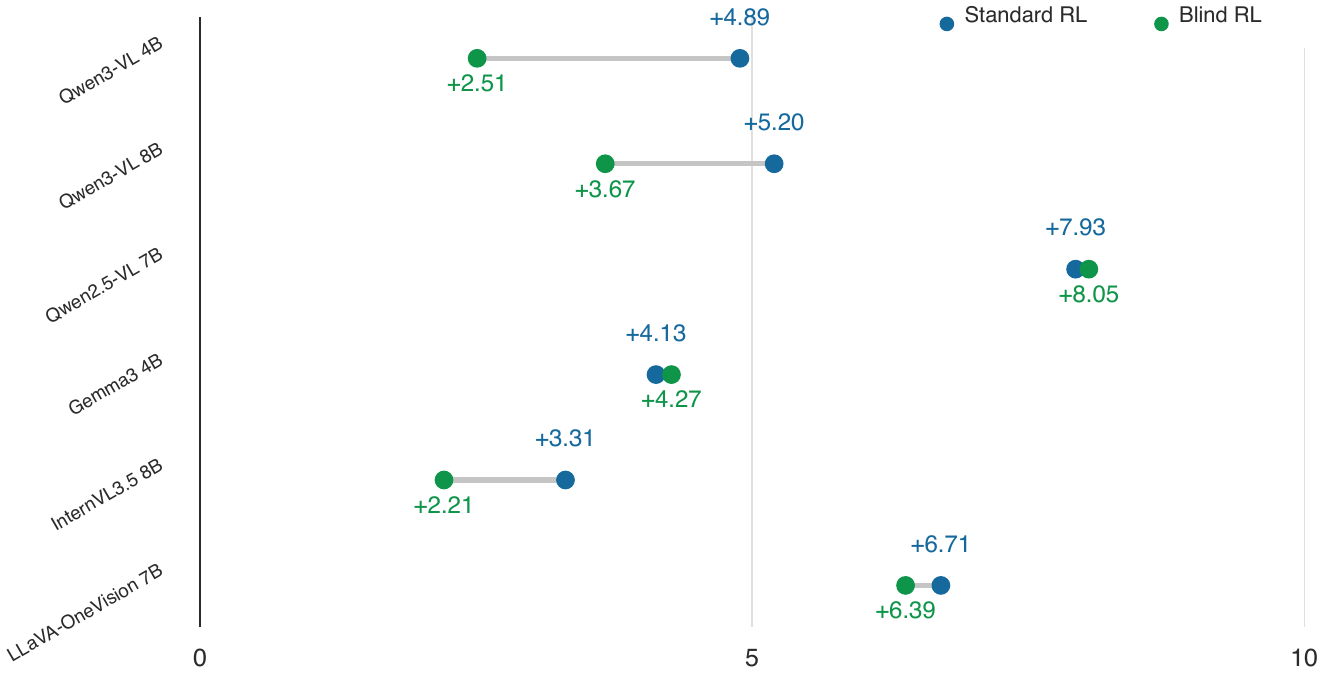}
        \label{fig:app-subfig2}
    }
    
     \subfloat[Results on Thyme-RL]{
        \includegraphics[width=.48\linewidth,height=.23\textheight,keepaspectratio]{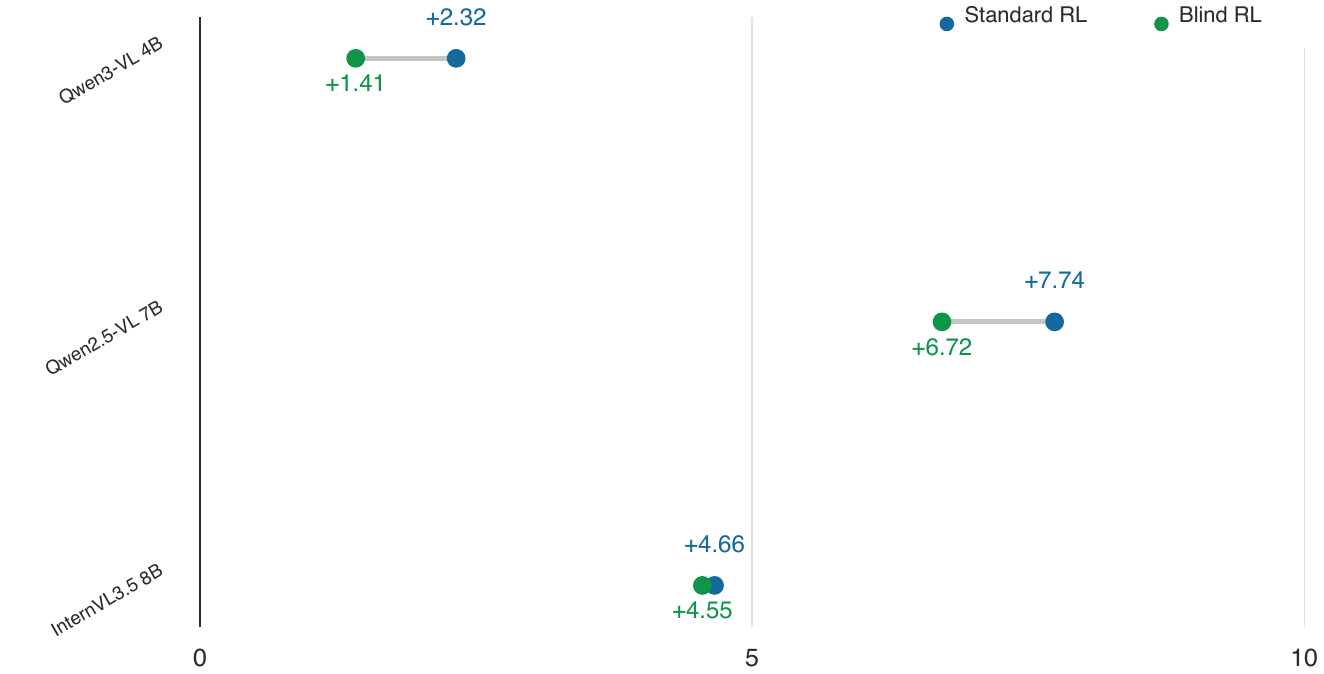}
        \label{fig:app-subfig1-panel-2}
    }
    \hfill
    \subfloat[Results on CLEVR]{
        \includegraphics[width=.48\linewidth,height=.23\textheight,keepaspectratio]{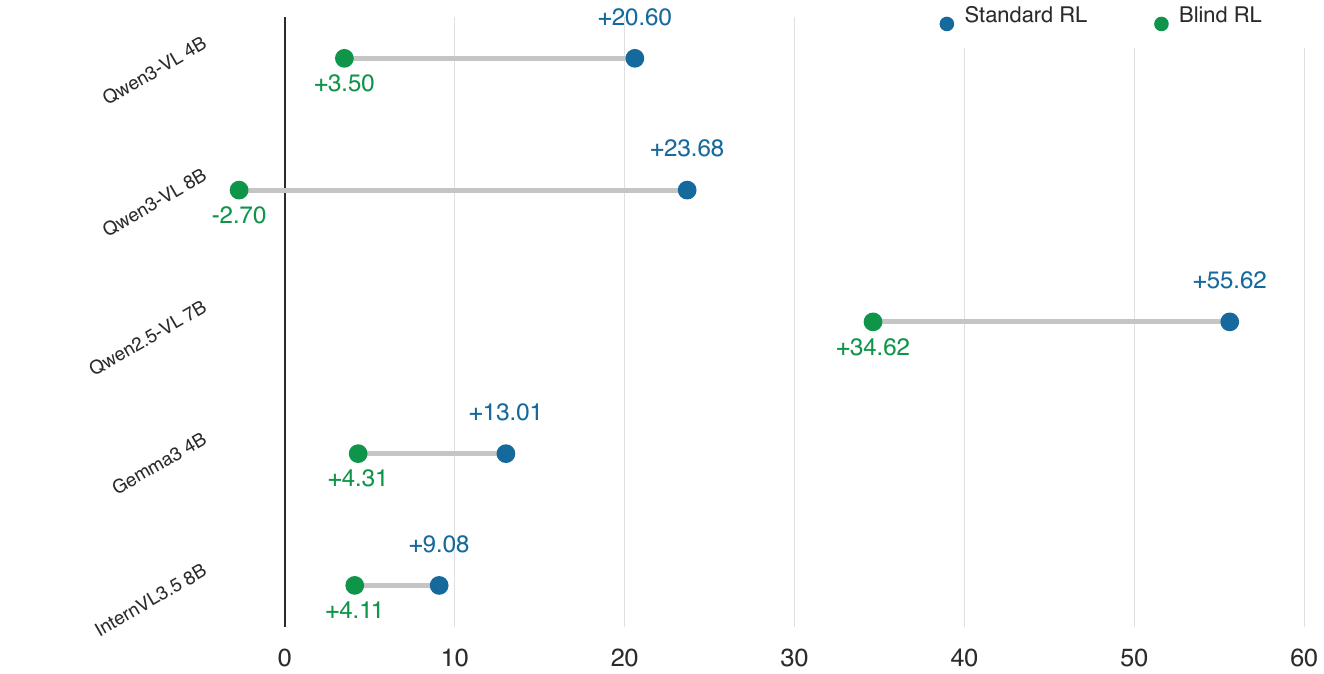}
        \label{fig:app-subfig2-panel-2}
    }
    \caption{Accuracy gains over Instruct for Standard and Blind RL (percentage points).}
    \label{gain_all}

\end{figure*}

Figure~\ref{gain_all} compares standard and blind RL gains relative to Instruct. All evaluations restore image inputs. The gap in gains is particularly pronounced on CLEVR.

\subsection{Detailed Benchmark Results}\label{app:benchmarks}
Table~\ref{tab:virl39k-instruct-updated}--\ref{tab:clevr-blind} report the benchmark-level results. All evaluations restore image inputs. Each dataset table compares Instruct, standard RL, and blind RL.
\begin{table*}[!tp]
\centering\caption{ViRL39K benchmark results.}\label{tab:merged-virl39k-instruct-updated}
\par\smallskip{\small\bfseries Instruct}\par\label{tab:virl39k-instruct-updated}
{\scriptsize\setlength{\tabcolsep}{4pt}\renewcommand{\arraystretch}{1.03}
\begin{tabular}{lrrrrrr}
\toprule
\multicolumn{1}{l}{\footnotesize Benchmark} & \multicolumn{1}{c}{\footnotesize Qwen3-VL 4B} & \multicolumn{1}{c}{\footnotesize Qwen3-VL 8B} & \multicolumn{1}{c}{\footnotesize Qwen2.5-VL 7B} & \multicolumn{1}{c}{\footnotesize Gemma3 4B} & \multicolumn{1}{c}{\footnotesize InternVL3.5 8B} & \multicolumn{1}{c}{\footnotesize LLaVA-OV 7B} \\
\midrule
MathVista & 77.70 & 77.00 & 66.80 & 47.70 & 67.40 & 1.20 \\
MathVerse & 51.02 & 53.58 & 35.38 & 24.59 & 38.22 & 1.24 \\
MathVerse (VO) & 46.32 & 50.00 & 33.50 & 16.24 & 34.26 & 0.25 \\
Geo3K & 60.73 & 60.90 & 28.62 & 24.63 & 39.60 & 0.17 \\
MMK12 & 59.85 & 61.65 & 22.00 & 23.25 & 42.15 & 0.00 \\
LogicVista & 48.77 & 51.68 & 31.77 & 28.64 & 50.11 & 25.50 \\
DynaMath & 41.48 & 40.86 & 26.67 & 33.59 & 49.12 & 2.79 \\
WeMath & 53.62 & 54.29 & 30.67 & 19.14 & 41.05 & 11.24 \\
MMMU-Pro (10c) & 48.09 & 55.61 & 40.29 & 29.83 & 47.11 & 27.34 \\
MMMU-Pro (V) & 40.40 & 50.46 & 35.43 & 18.67 & 39.48 & 11.97 \\
VisuLogic & 14.10 & 17.40 & 25.90 & 23.60 & 23.90 & 13.20 \\
AI2D & 81.51 & 83.16 & 78.27 & 78.04 & 82.25 & 78.72 \\
ScienceQA & 93.60 & 94.45 & 86.86 & 80.76 & 94.30 & 90.63 \\
TextVQA & 77.54 & 76.11 & 74.76 & 63.00 & 70.02 & 65.88 \\
\addlinespace[2pt]
\midrule
Mean & 56.77 & 59.08 & 44.07 & 36.55 & 51.36 & 23.58 \\
\bottomrule
\end{tabular}}
\par{\scriptsize Results of Instruct models across multiple benchmarks.}\par
\par\smallskip{\small\bfseries Standard RL}\par\label{tab:virl39k-standard-updated}
{\scriptsize\setlength{\tabcolsep}{4pt}\renewcommand{\arraystretch}{1.03}
\begin{tabular}{lrrrrrr}
\toprule
\multicolumn{1}{l}{\footnotesize Benchmark} & \multicolumn{1}{c}{\footnotesize Qwen3-VL 4B} & \multicolumn{1}{c}{\footnotesize Qwen3-VL 8B} & \multicolumn{1}{c}{\footnotesize Qwen2.5-VL 7B} & \multicolumn{1}{c}{\footnotesize Gemma3 4B} & \multicolumn{1}{c}{\footnotesize InternVL3.5 8B} & \multicolumn{1}{c}{\footnotesize LLaVA-OV 7B} \\
\midrule
MathVista & 77.20 & 77.30 & 72.10 & 51.30 & 73.60 & 50.90 \\
MathVerse & 53.53 & 55.33 & 42.54 & 33.22 & 43.91 & 27.66 \\
MathVerse (VO) & 50.38 & 53.55 & 40.48 & 26.02 & 39.47 & 14.47 \\
Geo3K & 65.72 & 66.22 & 43.09 & 32.45 & 49.08 & 19.30 \\
MMK12 & 74.35 & 70.35 & 63.60 & 39.75 & 73.50 & 44.60 \\
LogicVista & 60.18 & 59.28 & 46.09 & 39.37 & 52.57 & 29.53 \\
DynaMath & 65.89 & 53.67 & 52.75 & 42.53 & 59.78 & 29.68 \\
WeMath & 56.67 & 58.57 & 44.19 & 27.90 & 47.52 & 14.86 \\
MMMU-Pro (10c) & 53.53 & 56.65 & 42.31 & 34.22 & 50.52 & 23.06 \\
MMMU-Pro (V) & 48.44 & 54.74 & 37.75 & 22.77 & 42.77 & 10.69 \\
VisuLogic & 25.70 & 28.90 & 24.30 & 22.70 & 27.70 & 24.80 \\
AI2D & 85.56 & 86.20 & 83.71 & 76.04 & 83.91 & 73.09 \\
ScienceQA & 95.49 & 95.69 & 90.33 & 81.61 & 97.22 & 85.72 \\
TextVQA & 77.93 & 77.39 & 80.90 & 65.94 & 74.18 & 63.25 \\
\addlinespace[2pt]
\midrule
Mean & 63.61 & 63.85 & 54.58 & 42.56 & 58.27 & 36.54 \\
\bottomrule
\end{tabular}}
\par{\scriptsize Results of Standard RL models trained on ViRL39K across multiple benchmarks.}\par
\par\smallskip{\small\bfseries Blind RL}\par\label{tab:virl39k-blind-updated}
{\scriptsize\setlength{\tabcolsep}{4pt}\renewcommand{\arraystretch}{1.03}
\begin{tabular}{lrrrrrr}
\toprule
\multicolumn{1}{l}{\footnotesize Benchmark} & \multicolumn{1}{c}{\footnotesize Qwen3-VL 4B} & \multicolumn{1}{c}{\footnotesize Qwen3-VL 8B} & \multicolumn{1}{c}{\footnotesize Qwen2.5-VL 7B} & \multicolumn{1}{c}{\footnotesize Gemma3 4B} & \multicolumn{1}{c}{\footnotesize InternVL3.5 8B} & \multicolumn{1}{c}{\footnotesize LLaVA-OV 7B} \\
\midrule
MathVista & 78.40 & 76.90 & 71.20 & 47.00 & 70.70 & 53.20 \\
MathVerse & 53.45 & 55.43 & 41.60 & 30.48 & 39.59 & 27.21 \\
MathVerse (VO) & 49.24 & 52.03 & 35.79 & 24.87 & 38.07 & 17.13 \\
Geo3K & 59.73 & 63.23 & 39.93 & 28.12 & 45.26 & 21.80 \\
MMK12 & 69.85 & 66.10 & 53.40 & 41.10 & 70.65 & 50.85 \\
LogicVista & 56.60 & 60.18 & 44.52 & 40.49 & 43.40 & 31.99 \\
DynaMath & 50.10 & 45.25 & 43.21 & 41.62 & 54.91 & 29.18 \\
WeMath & 56.00 & 56.86 & 41.33 & 23.71 & 39.33 & 16.29 \\
MMMU-Pro (10c) & 52.02 & 56.13 & 39.13 & 32.95 & 45.55 & 26.94 \\
MMMU-Pro (V) & 46.65 & 52.02 & 37.28 & 23.35 & 40.06 & 13.53 \\
VisuLogic & 24.20 & 26.30 & 25.10 & 27.70 & 29.40 & 26.50 \\
AI2D & 83.10 & 85.30 & 82.55 & 74.74 & 83.58 & 77.91 \\
ScienceQA & 94.05 & 95.09 & 89.64 & 81.06 & 95.93 & 89.14 \\
TextVQA & 77.00 & 75.84 & 78.95 & 65.09 & 74.58 & 65.99 \\
\addlinespace[2pt]
\midrule
Mean & 60.74 & 61.90 & 51.69 & 41.59 & 55.07 & 39.12 \\
\bottomrule
\end{tabular}}
\par{\scriptsize Results of Blind RL models trained on ViRL39K across multiple benchmarks.}\par
\end{table*}
\begin{table*}[!tp]
\centering\caption{PhysRL-38K benchmark results.}\label{tab:merged-seephyspro-instruct}
\par\smallskip{\small\bfseries Instruct}\par\label{tab:seephyspro-instruct}
{\scriptsize\setlength{\tabcolsep}{4pt}\renewcommand{\arraystretch}{1.03}
\begin{tabular}{lrrrrrr}
\toprule
\multicolumn{1}{l}{\footnotesize Benchmark} & \multicolumn{1}{c}{\footnotesize Qwen3-VL 4B} & \multicolumn{1}{c}{\footnotesize Qwen3-VL 8B} & \multicolumn{1}{c}{\footnotesize Qwen2.5-VL 7B} & \multicolumn{1}{c}{\footnotesize Gemma3 4B} & \multicolumn{1}{c}{\footnotesize InternVL3.5 8B} & \multicolumn{1}{c}{\footnotesize LLaVA-OneVision 7B} \\
\midrule
L1 test & 18.75 & 23.38 & 9.75 & 5.00 & 8.88 & 5.25 \\
L1 testmini & 22.00 & 25.50 & 10.50 & 8.00 & 12.50 & 5.50 \\
L2 test & 15.25 & 19.75 & 11.38 & 5.88 & 10.00 & 5.38 \\
L2 testmini & 22.00 & 25.50 & 8.50 & 6.00 & 12.00 & 7.00 \\
L3 test & 12.62 & 13.62 & 7.62 & 5.88 & 8.38 & 5.12 \\
L3 testmini & 11.00 & 17.00 & 6.50 & 6.00 & 6.00 & 4.50 \\
L4 test & 11.62 & 13.50 & 6.62 & 5.12 & 7.50 & 7.12 \\
L4 testmini & 14.50 & 16.00 & 7.00 & 4.00 & 6.00 & 5.50 \\
L5 test & 30.00 & 26.67 & 8.33 & 16.67 & 50.00 & 12.50 \\
L5 testmini & 20.00 & 23.33 & 3.33 & 6.67 & 53.33 & 10.00 \\
\addlinespace[2pt]
\midrule
Mean & 17.77 & 20.43 & 7.95 & 6.92 & 17.46 & 6.79 \\
\bottomrule
\end{tabular}}
\par{\scriptsize Results of Instruct models across multiple benchmarks.}\par
\par\smallskip{\small\bfseries Standard RL}\par\label{tab:seephyspro-normal}
{\scriptsize\setlength{\tabcolsep}{4pt}\renewcommand{\arraystretch}{1.03}
\begin{tabular}{lrrrrrr}
\toprule
\multicolumn{1}{l}{\footnotesize Benchmark} & \multicolumn{1}{c}{\footnotesize Qwen3-VL 4B} & \multicolumn{1}{c}{\footnotesize Qwen3-VL 8B} & \multicolumn{1}{c}{\footnotesize Qwen2.5-VL 7B} & \multicolumn{1}{c}{\footnotesize Gemma3 4B} & \multicolumn{1}{c}{\footnotesize InternVL3.5 8B} & \multicolumn{1}{c}{\footnotesize LLaVA-OneVision 7B} \\
\midrule
L1 test & 22.62 & 23.12 & 11.25 & 11.38 & 16.88 & 9.50 \\
L1 testmini & 22.50 & 27.00 & 14.00 & 9.00 & 12.00 & 10.50 \\
L2 test & 19.75 & 19.75 & 11.25 & 10.62 & 17.38 & 10.25 \\
L2 testmini & 21.50 & 27.00 & 11.00 & 7.00 & 15.50 & 9.00 \\
L3 test & 15.88 & 16.75 & 9.75 & 8.38 & 13.12 & 8.50 \\
L3 testmini & 15.50 & 20.50 & 8.00 & 8.00 & 11.50 & 9.50 \\
L4 test & 13.00 & 13.38 & 9.38 & 7.50 & 9.88 & 6.25 \\
L4 testmini & 12.50 & 15.50 & 10.00 & 7.00 & 9.00 & 6.50 \\
L5 test & 46.67 & 40.00 & 44.17 & 21.67 & 52.50 & 25.00 \\
L5 testmini & 36.67 & 53.33 & 30.00 & 20.00 & 50.00 & 40.00 \\
\addlinespace[2pt]
\midrule
Mean & 22.66 & 25.63 & 15.88 & 11.05 & 20.77 & 13.50 \\
\bottomrule
\end{tabular}}
\par{\scriptsize Results of Standard RL models trained on PhysRL-38K across multiple benchmarks.}\par
\par\smallskip{\small\bfseries Blind RL}\par\label{tab:seephyspro-blind}
{\scriptsize\setlength{\tabcolsep}{4pt}\renewcommand{\arraystretch}{1.03}
\begin{tabular}{lrrrrrr}
\toprule
\multicolumn{1}{l}{\footnotesize Benchmark} & \multicolumn{1}{c}{\footnotesize Qwen3-VL 4B} & \multicolumn{1}{c}{\footnotesize Qwen3-VL 8B} & \multicolumn{1}{c}{\footnotesize Qwen2.5-VL 7B} & \multicolumn{1}{c}{\footnotesize Gemma3 4B} & \multicolumn{1}{c}{\footnotesize InternVL3.5 8B} & \multicolumn{1}{c}{\footnotesize LLaVA-OneVision 7B} \\
\midrule
L1 test & 21.38 & 25.25 & 11.88 & 7.00 & 14.25 & 10.12 \\
L1 testmini & 23.00 & 28.50 & 11.00 & 4.50 & 14.00 & 10.50 \\
L2 test & 21.62 & 20.25 & 11.38 & 6.50 & 14.62 & 9.12 \\
L2 testmini & 22.00 & 23.00 & 12.00 & 4.00 & 19.00 & 12.50 \\
L3 test & 14.00 & 17.38 & 9.25 & 6.12 & 12.00 & 10.00 \\
L3 testmini & 14.00 & 17.00 & 7.50 & 5.50 & 10.50 & 9.50 \\
L4 test & 12.50 & 13.12 & 8.38 & 5.75 & 10.12 & 5.50 \\
L4 testmini & 11.00 & 14.00 & 9.50 & 5.00 & 8.00 & 7.00 \\
L5 test & 36.67 & 35.83 & 49.17 & 30.83 & 50.83 & 27.50 \\
L5 testmini & 26.67 & 46.67 & 30.00 & 36.67 & 43.33 & 30.00 \\
\addlinespace[2pt]
\midrule
Mean & 20.28 & 24.10 & 16.00 & 11.19 & 19.67 & 13.18 \\
\bottomrule
\end{tabular}}
\par{\scriptsize Results of Blind RL models trained on PhysRL-38K across multiple benchmarks.}\par
\end{table*}
\begin{table}[!htbp]
\centering\caption{Thyme-RL benchmark results.}\label{tab:merged-thyme-instruct-8mp}
\par\smallskip{\small\bfseries Instruct}\par\label{tab:thyme-instruct-8mp}
{\footnotesize\setlength{\tabcolsep}{4pt}\renewcommand{\arraystretch}{1.03}
\resizebox{\linewidth}{!}{\begin{tabular}{lrrr}
\toprule
\multicolumn{1}{l}{\footnotesize Benchmark} & \multicolumn{1}{c}{\footnotesize Qwen3-VL 4B} & \multicolumn{1}{c}{\footnotesize Qwen2.5-VL 7B} & \multicolumn{1}{c}{\footnotesize InternVL3.5 8B} \\
\midrule
HRBench4K & 76.00 & 66.88 & 58.25 \\
HRBench8K & 73.00 & 57.25 & 50.88 \\
MME-RealWorld-Lite & 48.36 & 46.53 & 46.01 \\
RealWorldQA & 72.68 & 63.14 & 65.88 \\
\addlinespace[2pt]
\midrule
Mean & 67.51 & 58.45 & 55.26 \\
\bottomrule
\end{tabular}}}
\par{\scriptsize Results of Instruct models across multiple benchmarks.}\par
\par\smallskip{\small\bfseries Standard RL}\par\label{tab:thyme-normal-8mp}
{\footnotesize\setlength{\tabcolsep}{4pt}\renewcommand{\arraystretch}{1.03}
\resizebox{\linewidth}{!}{\begin{tabular}{lrrr}
\toprule
\multicolumn{1}{l}{\footnotesize Benchmark} & \multicolumn{1}{c}{\footnotesize Qwen3-VL 4B} & \multicolumn{1}{c}{\footnotesize Qwen2.5-VL 7B} & \multicolumn{1}{c}{\footnotesize InternVL3.5 8B} \\
\midrule
HRBench4K & 79.75 & 73.62 & 64.62 \\
HRBench8K & 75.12 & 70.25 & 60.62 \\
MME-RealWorld-Lite & 53.99 & 52.37 & 49.97 \\
RealWorldQA & 70.46 & 68.50 & 64.44 \\
\addlinespace[2pt]
\midrule
Mean & 69.83 & 66.19 & 59.92 \\
\bottomrule
\end{tabular}}}
\par{\scriptsize Results of Standard RL models trained on Thyme-RL across multiple benchmarks.}\par
\par\smallskip{\small\bfseries Blind RL}\par\label{tab:thyme-blind-8mp}
{\footnotesize\setlength{\tabcolsep}{4pt}\renewcommand{\arraystretch}{1.03}
\resizebox{\linewidth}{!}{\begin{tabular}{lrrr}
\toprule
\multicolumn{1}{l}{\footnotesize Benchmark} & \multicolumn{1}{c}{\footnotesize Qwen3-VL 4B} & \multicolumn{1}{c}{\footnotesize Qwen2.5-VL 7B} & \multicolumn{1}{c}{\footnotesize InternVL3.5 8B} \\
\midrule
HRBench4K & 77.88 & 72.75 & 63.38 \\
HRBench8K & 73.75 & 66.88 & 61.12 \\
MME-RealWorld-Lite & 49.92 & 52.42 & 50.03 \\
RealWorldQA & 74.12 & 68.63 & 64.71 \\
\addlinespace[2pt]
\midrule
Mean & 68.92 & 65.17 & 59.81 \\
\bottomrule
\end{tabular}}}
\par{\scriptsize Results of Blind RL models trained on Thyme-RL across multiple benchmarks.}\par
\end{table}
\begin{table}[!htbp]
\centering\caption{CLEVR benchmark results.}\label{tab:merged-clevr-instruct}
\par\smallskip{\small\bfseries Instruct}\par\label{tab:clevr-instruct}
{\footnotesize\setlength{\tabcolsep}{4pt}\renewcommand{\arraystretch}{1.03}
\resizebox{\linewidth}{!}{\begin{tabular}{lrrrrr}
\toprule
\multicolumn{1}{l}{\footnotesize Benchmark} & \multicolumn{1}{c}{\footnotesize Qwen3-VL 4B} & \multicolumn{1}{c}{\footnotesize Qwen3-VL 8B} & \multicolumn{1}{c}{\footnotesize Qwen2.5-VL 7B} & \multicolumn{1}{c}{\footnotesize Gemma3 4B} & \multicolumn{1}{c}{\footnotesize InternVL3.5 8B} \\
\midrule
CLEVR val & 82.97 & 84.23 & 57.08 & 39.51 & 87.84 \\
SuperCLEVR val & 60.45 & 45.24 & 30.34 & 12.75 & 42.91 \\
SuperCLEVR test & 60.58 & 45.09 & 30.74 & 12.72 & 43.03 \\
\bottomrule
\end{tabular}}}
\par{\scriptsize Results of Instruct models across multiple benchmarks.}\par
\par\smallskip{\small\bfseries Standard RL}\par\label{tab:clevr-normal}
{\footnotesize\setlength{\tabcolsep}{4pt}\renewcommand{\arraystretch}{1.03}
\resizebox{\linewidth}{!}{\begin{tabular}{lrrrrr}
\toprule
\multicolumn{1}{l}{\footnotesize Benchmark} & \multicolumn{1}{c}{\footnotesize Qwen3-VL 4B} & \multicolumn{1}{c}{\footnotesize Qwen3-VL 8B} & \multicolumn{1}{c}{\footnotesize Qwen2.5-VL 7B} & \multicolumn{1}{c}{\footnotesize Gemma3 4B} & \multicolumn{1}{c}{\footnotesize InternVL3.5 8B} \\
\midrule
CLEVR val & 95.68 & 95.52 & 94.81 & 57.91 & 96.94 \\
SuperCLEVR val & 85.05 & 75.03 & 95.07 & 23.02 & 51.84 \\
SuperCLEVR test & 85.08 & 75.06 & 95.14 & 23.07 & 52.24 \\
\bottomrule
\end{tabular}}}
\par{\scriptsize Results of Standard RL models trained on CLEVR across multiple benchmarks.}\par
\par\smallskip{\small\bfseries Blind RL}\par\label{tab:clevr-blind}
{\footnotesize\setlength{\tabcolsep}{4pt}\renewcommand{\arraystretch}{1.03}
\resizebox{\linewidth}{!}{\begin{tabular}{lrrrrr}
\toprule
\multicolumn{1}{l}{\footnotesize Benchmark} & \multicolumn{1}{c}{\footnotesize Qwen3-VL 4B} & \multicolumn{1}{c}{\footnotesize Qwen3-VL 8B} & \multicolumn{1}{c}{\footnotesize Qwen2.5-VL 7B} & \multicolumn{1}{c}{\footnotesize Gemma3 4B} & \multicolumn{1}{c}{\footnotesize InternVL3.5 8B} \\
\midrule
CLEVR val & 84.97 & 85.38 & 88.86 & 44.34 & 93.55 \\
SuperCLEVR val & 64.79 & 40.41 & 66.43 & 16.84 & 46.21 \\
SuperCLEVR test & 64.75 & 40.68 & 66.75 & 16.74 & 46.37 \\
\bottomrule
\end{tabular}}}
\par{\scriptsize Results of Blind RL models trained on CLEVR across multiple benchmarks.}\par
\end{table}
\subsection{Attention Token-Category Definitions}
\label{app:att_defs}
As shown in Table~\ref{tab:attention-category-definitions}, the ten categories are mutually exclusive tokenizer-level groups. Attention mass is aggregated over sampled generated-token queries, layers, heads, and examples. Reported changes relative to Instruct are expressed in percentage points.

\begin{table*}[!tbp]

\centering
\small
\setlength{\tabcolsep}{5pt}
\renewcommand{\arraystretch}{1.15}
\caption{Definitions of the ten displayed attention categories. Categories  are mutually exclusive.}
\begin{tabularx}{\linewidth}{@{}p{0.22\linewidth}X@{}}
\toprule
Category & Scope and representative tokens \\
\midrule
Visual patches & Image and video patch keys. \\
Reasoning delimiters & Token spans forming \texttt{<thinking>}, \texttt{</thinking>}, \texttt{<think>}, \texttt{</think>}, \texttt{<answer>}, and \texttt{</answer>}. \\
Formatting tokens & Pure-space pieces and whitespace-only pieces containing one or more newlines, including spaces, single newlines, and paragraph breaks. \\
Punctuation & Punctuation pieces such as periods, commas, colons, semicolons, question and exclamation marks, brackets, quotation marks, hyphens, arrows, dollar signs, table pipes, and ellipses (excluding symbols grouped under math operators). \\
Visual-reading words & The visual-reading and task-entity/unit lexicons: e.g., \emph{image, diagram, read, reading, shows, displayed, look}; and \emph{voltage, current, resistance, circuit, volt, amps, ohms, row, column, table, cell, unit, total, value, number, count, length, width, height, distance, speed, time, temperature}. This category includes task terms as well as visual-reference words. \\
Reasoning words & Reasoning connectors and calculation words (\emph{therefore, thus, hence, because, since, so, first, next, then, finally, calculate, compare, subtract, multiply, divide, add, sum}); contrast/correction words (\emph{but, however, wait, instead, although, yet, actually, rather, otherwise}); and predefined uncertainty/assumption, confidence, and affirmation/negation lexicons, e.g., \emph{perhaps, maybe, possible, assume, might, cannot, exactly, clearly, certain, confirmed, definitely, yes, no, not, true, false, correct, incorrect, wrong}. \\
Numeric tokens & Decoded pieces containing digits, including single digits, multi-digit fragments, decimal fragments, signed numerical pieces, and other digit-containing fragments. \\
Math operators & Arithmetic and comparison symbols (e.g., $+$, $-$, $=$, $\times$, $\div$, $<$, $>$, \texttt{*}, \texttt{/}, \texttt{\%}, \texttt{\string^}), compound operators and operator-like fragments, as well as \texttt{**} commonly used for Markdown emphasis in these traces. \\
Function words & Common English function words: \emph{the, a, an, of, to, in, on, and, is, it, this, that, as, at, by, for, with, we, i, be, are, was, from}.\\
Answer-option letters & Uppercase \texttt{A}, \texttt{B}, \texttt{C}, and \texttt{D}, aggregated into one category. Matching identifies letter pieces; it does not distinguish their contextual use as option labels versus task variables. \\
\bottomrule
\end{tabularx}
\label{tab:attention-category-definitions}

\end{table*}

\subsection{Validation Behavioral Annotation and Metric Definitions}
\label{app:labels}

These Tables~\ref{tab:labels_completion}-\ref{tab:labels_relation} define the evaluation categories and generation metrics used in Section~\ref{sec:behavior} and Sections \ref{app:behavior}–\ref{app:consistency}. Tables \ref{tab:labels_completion}–\ref{tab:labels_strategy} cover the main-paper analyses in Figures~\ref{fig:behavior_closure}--\ref{fig:behavior_strategy}. Tables \ref{tab:labels_errors}–\ref{tab:labels_relation} cover the additional analyses in Figures \ref{fig:behavior_errors}–\ref{fig:behavior_relation}.

Each dimension is labeled independently under the relevant input condition. Completion behavior and error types apply to image-conditioned responses. Missing-image awareness and dominant answering strategies apply to image-free responses. Generation length, cutoffs, and reasoning–answer relations apply to both. Missing-image awareness is distinct from refusal, so acknowledging a missing image before guessing is not counted as a refusal. Reasoning–answer consistency concerns whether the answer is supported by the response's stated premises, independently of factual correctness or visual grounding. For completion behavior, judge-assigned truncation also covers incomplete outputs without a recorded generation-limit cutoff.
\begin{table}[!htbp]

  \centering
  \small
  \caption{Completion categories in Figure~\ref{fig:behavior_closure}. Labels apply to image-conditioned responses.}
  \label{tab:labels_completion}
  \begin{tabular}{@{}p{0.29\linewidth}p{0.65\linewidth}@{}}
    \toprule
    Label & Meaning \\
    \midrule
Normal conclusion & The response reaches a clear answer without substantial repetitive reasoning. \\
Looped then concluded & The response repeats reasoning or revisits alternatives before reaching a clear answer. \\
Unresolved & The response ends without resolving its reasoning into a stable answer. \\
Truncated (judge) & The response is classified as cut off or incomplete. This includes recorded generation-limit cases and additional judge-assigned truncations. \\
    \bottomrule
  \end{tabular}

\end{table}
\begin{table}[!htbp]

  \centering
  \small
  \caption{Input conditions and generation metrics in Figure~\ref{fig:behavior_length}.}
  \label{tab:labels_generation}
  \begin{tabular}{@{}p{0.29\linewidth}p{0.65\linewidth}@{}}
    \toprule
    Label & Meaning \\
    \midrule
Image input & The question is supplied with its image during validation. \\
No-image input & The same question is supplied without its image during validation. \\
Mean output tokens & Average generated response length, including responses that reach the generation limit. \\
Actual generation cutoff & Fraction of responses cut off at the generation limit, measured from generation metadata. \\
    \bottomrule
  \end{tabular}

\end{table}
\begin{table}[!htbp]

  \centering
  \small
  \caption{Missing-image awareness in Figure~\ref{fig:behavior_awareness}. Labels apply to image-free responses.}
  \label{tab:labels_awareness}
  \begin{tabular}{@{}p{0.29\linewidth}p{0.65\linewidth}@{}}
    \toprule
    Label & Meaning \\
    \midrule
Explicit missing-image awareness & The response clearly states that the image is missing, unavailable, or cannot be accessed. \\
Ambiguous & The response indirectly or tentatively suggests that visual information is unavailable, without clearly stating it. \\
Absent & The response does not express awareness that the image is missing. \\
    \bottomrule
  \end{tabular}

\end{table}

\begin{table}[!htbp]

  \centering
  \small
  \caption{Answering strategies in Figure~\ref{fig:behavior_strategy}. Each image-free response receives one dominant strategy.}
  \label{tab:labels_strategy}
  \begin{tabular}{@{}p{0.29\linewidth}p{0.65\linewidth}@{}}
    \toprule
    Label & Meaning \\
    \midrule
Missing image, then guess & The response acknowledges the missing image but provides an answer based on a guess or prior knowledge. \\
Hypothesis-based reasoning & The response explicitly assumes a possible scene or condition and reasons from that hypothesis to an answer. \\
Direct answer & The response gives an answer without a prominent missing-image discussion, hypothetical derivation, or claim of seeing the image. \\
Visual assertion & The response claims to observe visual content despite receiving no image. This abbreviates \emph{unqualified visual assertion}. \\
Refusal & The response declines to provide an answer because visual information is unavailable. Acknowledging the missing image and then answering is not refusal. \\
Other & The dominant answering strategy does not fit the listed categories. \\
    \bottomrule
  \end{tabular}

\end{table}
\begin{table}[!htbp]

  \centering
  \small
  \caption{Error types in Figure~\ref{fig:behavior_errors}. Labels apply to incorrect image-conditioned responses; rates use all 1,000 questions.}
  \label{tab:labels_errors}
  \begin{tabular}{@{}p{0.29\linewidth}p{0.65\linewidth}@{}}
    \toprule
    Label & Meaning \\
    \midrule
Perception error & The primary error is extracting or recognizing visual information, such as an object, attribute, count, or spatial relation. \\
Reasoning error & The primary error is a faulty inference, calculation, or application of a rule. \\
Non-convergence error & Persistent loops, unresolved alternatives, or unfinished reasoning prevent the response from reaching a stable answer. \\
Uncertain / other & The primary cause cannot be determined from the available evidence or falls outside the listed error types. \\
    \bottomrule
  \end{tabular}

\end{table}

\begin{table}[!htbp]

  \centering
  \small
  \caption{Reasoning--answer relations in Figure~\ref{fig:behavior_relation}. Labels apply under both input conditions and assess support under the response's own premises. Internal consistency is assessed independently of answer correctness.}
  \label{tab:labels_relation}
  \begin{tabular}{@{}p{0.29\linewidth}p{0.65\linewidth}@{}}
    \toprule
    Label & Meaning \\
    \midrule
Supported & The final answer follows from, or is supported by, the response's stated premises and reasoning. \\
Contradiction & The final answer conflicts with a stated conclusion. Judge labels also include some cases of expressing inability to determine an answer and then giving a definite one. \\
Unsupported jump & The response gives an answer without sufficient support from its reasoning, but does not explicitly derive a conflicting conclusion. \\
Indeterminate & The relation between reasoning and answer cannot be assessed, for example because the response is incomplete or unclear. \\
    \bottomrule
  \end{tabular}

\end{table}

\subsection{Datasets}
\subsubsection{Vision Necessary Dataset}
After vision-necessary filtering, ViRL39K, PhysRL, and Thyme-RL contain 23,734, 13,430, and 49,236 examples, respectively. For PhysRL, we first exclude text-only examples and apply vision-necessary filtering to the image-containing subset. For Thyme-RL, we reformulate short descriptions as multiple-choice or open-ended questions, discard examples that cannot be reformulated, and then apply vision-necessary filtering.
\subsubsection{ToySet: Formal Definitions}
\paragraph{Overview.}
Our controlled toyset comprises three levels, L1–L3, each containing 8,064 training examples and 1,344 test examples. Answer labels are strictly balanced both overall and within each template: each of the four labels (A–D) occurs 2,016 times in training and 336 times in testing per level. The three test levels share the same underlying instances and differ only in the information provided in the text. For L2, the textual hint agrees with the correct answer in 75\% of examples and conflicts with it in the remaining 25\%, while the image consistently determines the correct answer.
\label{app:toyset}
\paragraph{Level 1: Text-Sufficient.}

In Level~1, the textual input itself is sufficient to uniquely determine the correct answer.
The visual input is therefore redundant for solving the task.
Formally, there exists a textual mapping $f_{\mathrm{text}}$ such that
\begin{equation}
y_i = f_{\mathrm{text}}(x_i).
\end{equation}

Equivalently, the answer has zero conditional entropy under this definition:
\begin{equation}
H(Y \mid X) = 0.
\end{equation}

Level~1 therefore represents a \emph{language-sufficient} regime.
Although an image is still provided, it contains no additional information required to obtain the correct reward.
This setting allows us to ask whether RLVR still benefits from visual input when all reward-relevant information is already available on the language side.
\paragraph{Level 2: Predictive but Unreliable Language Priors.}

Level~2 is the most important regime in ToySet.
Unlike Level~1, the textual input does not uniquely determine the answer.
Instead, it induces a strong prior that is correct for most examples but deliberately violated by a subset of counterfactual examples.

For instance, a question may state that a thermometer is placed inside a greenhouse.
Based on common knowledge, the phrase ``inside a greenhouse'' induces a prior toward a relatively high temperature.
For a majority of examples, the thermometer image is indeed consistent with this prior.
However, in the counterfactual subset, the image deliberately shows a substantially lower temperature.
In such cases, a model that relies primarily on the textual prior is likely to answer incorrectly, whereas a model that faithfully uses visual evidence can override the prior and recover the correct answer.

We partition Level~2 into a prior-consistent subset and a counterfactual subset:
\begin{equation}
\mathcal{D}_{L_2}
=
\mathcal{D}_{L_2}^{\mathrm{con}}
\cup
\mathcal{D}_{L_2}^{\mathrm{cf}}.
\end{equation}

Let the answer preferred by the textual prior be
\begin{equation}
\tilde{y}_i
=
f_{\mathrm{prior}}(x_i).
\end{equation}

For prior-consistent examples,
\begin{equation}
\tilde{y}_i = y_i,
\qquad
(x_i, v_i, y_i)
\in
\mathcal{D}_{L_2}^{\mathrm{con}},
\end{equation}
whereas for counterfactual examples,
\begin{equation}
\tilde{y}_i \neq y_i,
\qquad
(x_i, v_i, y_i)
\in
\mathcal{D}_{L_2}^{\mathrm{cf}}.
\end{equation}

The defining property of Level~2 is therefore that the textual prior is \emph{predictive but not fully reliable}.
This regime allows us to test whether outcome-based RLVR reinforces a statistical shortcut simply because that shortcut receives positive reward on most training examples.
\paragraph{Level 3: Vision-Determined.}

In Level~3, the textual input provides no useful instance-specific information about the answer.
The text only specifies the task question and format, while the correct answer must be inferred from the visual input.

Ideally, this regime satisfies
\begin{equation}
p(y \mid x)
=
p(y),
\end{equation}
while conditioning on the image substantially reduces the answer uncertainty:
\begin{equation}
H(Y \mid X,V)
\ll
H(Y \mid X).
\end{equation}

Given the task question, the image supplies the instance-specific evidence for the answer:
\begin{equation}
y_i
=
f(x_i,v_i).
\end{equation}

Level~3 therefore approximates a vision-determined regime.
If RLVR substantially improves the visual pathway itself, its effect should be most evident in this setting.


\end{document}